\documentclass[letterpaper]{article} 
\PassOptionsToPackage{table}{xcolor}
\usepackage{aaai2026}  
\copyrightyear{2027}
\usepackage{times}  
\usepackage{helvet}  
\usepackage{courier}  
\usepackage[hyphens]{url}  
\usepackage{graphicx} 
\usepackage{natbib}  
\usepackage{caption} 
\usepackage{algorithm}
\usepackage{algorithmic}
\usepackage{booktabs}
\usepackage{multirow}
\usepackage{makecell}
\usepackage{pifont}
\usepackage{fontawesome5}
\usepackage{amssymb} 
\definecolor{rowgray}{gray}{0.965}
\usepackage{tabularx}
\usepackage{enumitem}
\usepackage{tcolorbox}
\tcbuselibrary{skins,breakable}
\usepackage{amsmath}
\usepackage{newfloat}
\usepackage{listings}
\DeclareCaptionStyle{ruled}{labelfont=normalfont,labelsep=colon,strut=off} 
\floatstyle{ruled}
\newfloat{listing}{tb}{lst}{}
\floatname{listing}{Listing}
\title{M$^3$-Bench: Can Vision-Language Models Read Assembly Manuals Like Humans?}
\author{
    Qi Zheng\textsuperscript{\rm 1}\equalcontrib,
    Chaoran Zhang\textsuperscript{\rm 1}\equalcontrib,
    Xingran Sun\textsuperscript{\rm 1}\equalcontrib,
    Qinghongbing Xie\textsuperscript{\rm 1},
    Yihan Sun\textsuperscript{\rm 1},
        Long Zeng\textsuperscript{\rm 1}\thanks{
        Corresponding author: Long Zeng
        (zenglong@sz.tsinghua.edu.cn).
    }
}

\affiliations{
    \textsuperscript{\rm 1}Tsinghua University\\
    zheng-q25@mails.tsinghua.edu.cn
}

\usepackage{bibentry}

\begin{document}

\maketitle

\begin{abstract}
Reading an assembly manual is a distinctly human skill, along a cognitive progression from perception to comparison to reasoning. 
It demands integrating what each part is (semantic), where it goes (spatial), and in what order the steps proceed (temporal) to understand the entire assembly process. 
Beyond its difficulty, reading a manual matters because it connects what a model sees to what will be built in the physical world, making manual reading a natural step toward 
Physical AI. It is a novel challenge for MLLMs to read manuals like humans. Thus, we introduce M$^3$-Bench, a \textbf{Multimodal} benchmark of 23,422 \textbf{Multi-image} QA pairs drawn from 65 real-world assembly \textbf{Manuals} across IKEA, LEGO, and Industrial domains.
Every question is labeled along a taxonomy that pairs three dimensions (semantic, spatial, temporal) with three cognitive levels (perception, comparison, reasoning), spanning 73 fine-grained sub-tasks. It further adds 5,081 unanswerable questions and 722 multi-turn sessions. Evaluating 33 MLLMs, we find even the best, GPT-5, reaches only 70.0\% overall and 41.9\% at the Reasoning level, while the strongest open-source model attains only 48.7\% overall. Together with further experiments, these results show that reading manuals remains far from solved for current MLLMs, and we hope M$^3$-Bench serves as a rigorous testbed for progress.
\end{abstract}

\begin{links}
    \link{Datasets}{https://huggingface.co/datasets/susu0521/M3Bench}
\end{links}

\section{Introduction}
Reading a step-by-step assembly manual is something people do routinely, yet it is a surprisingly demanding act of visual cognition. To turn a stack of parts into a finished product, a reader must recognize what each component is, infer where and in which orientation it attaches, and track in what order the steps unfold, fusing these semantic, spatial, and temporal cues to make sense of the entire assembly process. Cognitive science shows that human understanding of this process is layered, progressing from perceiving individual elements, to relating them across steps, to reasoning about the sequence as a whole~\cite{tenenbaum2011grow,lake2017building}. Modern multimodal large language models (MLLMs) excel at understanding a single image, but reading a manual requires relating and reasoning across many. Can they do it the way a human does?

This question matters beyond image understanding alone. While understanding an image ends at its description, reading a manual does not. A manual exists to be executed, and its endpoint is a real object in the physical world. This places manual understanding on the path from perceiving images toward physical AI~\cite{zador2023catalyzing,driess2023palme,ICLR2026_d676c05a}.


Recently, a growing body of benchmarks has emerged to evaluate MLLMs on multi-image understanding, yet none evaluates this ability as comprehensively as we do. These benchmarks largely evaluate semantic, spatial, or temporal abilities as separate tasks~\cite{meng2025mmiu,wang2025muirbench}, rather than testing whether a model can bring them together and reason at successively deeper levels, as understanding an assembly manual requires. Their images, moreover, are never meant to be acted on. Even ordered sequences such as video frames~\cite{fu2025video} are made to be watched, not built from. Assembly manuals are different: they are read precisely in order to build something real, yet they have not been used to benchmark MLLMs.

\begin{figure*}[t]
    \centering
    \includegraphics[width=\linewidth]{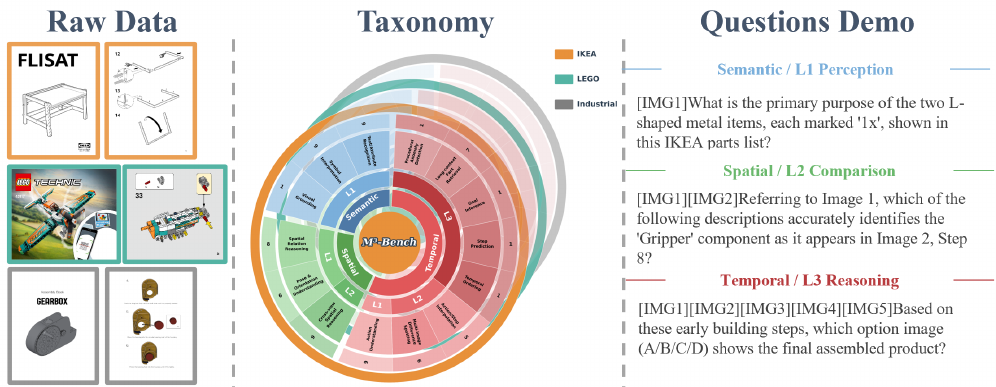}
    \caption{Overview of M$^3$-Bench: raw manuals from three domains (\textbf{left}), our taxonomy of three dimensions and three cognitive levels (\textbf{middle}), and example questions (\textbf{right}). See Figure~\ref{fig:task_examples} (Appendix~\ref{app:examples}) for full QA.}
    \label{fig:overview}
\end{figure*}

Motivated by this gap, we introduce M$^3$-Bench (Figure~\ref{fig:overview}), a comprehensive multi-image benchmark built from real-world assembly manuals. Our main contributions are as follows:
\begin{itemize}[leftmargin=*,itemsep=1pt,topsep=2pt]
    \item We organize multi-image understanding along three dimensions (Semantic, Spatial, Temporal) and three levels (Perception, Comparison, Reasoning), a hierarchy that mirrors the human cognitive process of reading a manual.
    \item M$^3$-Bench contains 23,422 QA pairs over the taxonomy, and adds 5,081 \emph{unanswerable} questions that test abstention and 722 \emph{multi-turn} sessions that test context retention across turns.
    \item We conduct a comprehensive evaluation of 33 MLLMs (15 closed-source, 18 open-source). Even the best model, GPT-5, reaches only 70.0\% overall and 41.9\% at the Reasoning level, showing that reading manuals like humans remains far from solved.
\end{itemize}

\section{Related Work}

\subsection{Multi-Image and Multimodal Benchmarks}
Many benchmarks evaluate MLLMs on multi-image understanding, covering multi-image relationships~\cite{meng2025mmiu,wang2025muirbench}, long-context comprehension~\cite{dingjie2024milebench,ma2024mmlongbench}, and sequential reasoning~\cite{wang2024mementos,Lyu_2026_CVPR}. A parallel line targets specific domains, such as mathematical~\cite{lu2024mathvista}, academic~\cite{yue2024mmmu}, and spatial~\cite{tang2025lego} reasoning. These benchmarks, however, evaluate semantic, spatial, or temporal skills largely as separate tasks, rather than requiring their combination across a cognitive hierarchy. Moreover, to our knowledge none jointly supports unanswerable questions~\cite{wang2025muirbench} and multi-turn~\cite{Lyu_2026_CVPR} evaluation.

\subsection{Benchmarks for Physical AI}
As physical AI advances rapidly, a growing set of benchmarks has emerged to evaluate physically grounded understanding~\cite{10611489,li2024thudlargescaledynamicindoor}, spanning video comprehension~\cite{fu2025video,li2024mvbench}, spatial cognition, and egocentric embodied reasoning~\cite{dang2025ecbench}. Yet these benchmarks test a model's understanding of what is observed, such as what a video shows, where objects lie, or what an agent sees, rather than its ability to follow step-by-step instructions toward a physical goal. Assembly manuals fill exactly this gap: they are instructions written for people to execute, forming a natural bridge between multi-image understanding and physical action~\cite{zhang2026assemplanner, zheng2025assemmate,zhang2026embodied,JIANG2026103923}, yet they have not been used to benchmark MLLMs.

\definecolor{ourblue}{RGB}{217,232,252}
\definecolor{zebragray}{gray}{0.93}
\definecolor{warnamber}{RGB}{245,158,11}
\newcommand{\cmark}{\textcolor{green!60!black}{\ding{51}}}
\newcommand{\xmark}{\textcolor{red!75!black}{\ding{55}}}
\newcommand{\warnicon}{{\scriptsize\textcolor{warnamber}{\faExclamationTriangle}}}

\begin{table*}[tbp]
\centering
\footnotesize
\setlength{\tabcolsep}{6pt}
\renewcommand{\arraystretch}{1.15}
\begin{tabular}{l c c c c c c c}
\toprule
\textbf{Benchmark} & \textbf{Samples} & \textbf{Avg Img (Range)} & \textbf{\# Sub-tasks} & \textbf{Ans.} & \textbf{CH} & \textbf{UA} & \textbf{MT} \\
\midrule
MathVista~\cite{lu2024mathvista}      & 6.1K  & 1.0 (1--1)  & 5  & MC+OE(T)   & \xmark & \xmark & \xmark \\
\rowcolor{zebragray}
MMMU~\cite{yue2024mmmu}               & 11.5K & 1.1 (1--7)  & 30 & MC+OE(T+I) & \xmark & \xmark & \xmark \\
SEED-Bench~\cite{li2024seed}          & \textbf{24K} & 2.7 (1--13) & 27 & MC(T+I) & \cmark & \xmark & \xmark \\
\rowcolor{zebragray}
MileBench~\cite{dingjie2024milebench} & 6.4K  & \textbf{15.2} (2--109\,\textsuperscript{\warnicon}) & 12 & MC+OE(T) & \xmark & \xmark & \xmark \\
MMIU~\cite{meng2025mmiu}              & 11.7K & 6.6 (2--32\,\textsuperscript{\warnicon}) & 52 & MC(T) & \xmark & \cmark & \xmark \\
\rowcolor{zebragray}
MUIRBENCH~\cite{wang2025muirbench}    & 2.6K  & 4.3 (2--9) & 12 & MC(T+I) & \xmark & \cmark & \xmark \\
LEGO-Puzzles~\cite{tang2025lego}      & 1.1K  & 4.8 (1--8) & 11 & MC(T+I) & \cmark & \xmark & \xmark \\
\rowcolor{zebragray}
VisChainBench~\cite{Lyu_2026_CVPR}    & 1.5K  & 14.0 (5--27) & 8 & MC(T+I) & \xmark & \xmark & \cmark \\
\midrule
\rowcolor{ourblue}
\textbf{M$^3$-Bench (Ours)}           & 23.4K & 4.0 (1--20) & \textbf{73} & \textbf{MC+OE(T+I)} & \cmark & \cmark & \cmark \\
\bottomrule
\end{tabular}
\caption{Comparison of M$^3$-Bench with representative multimodal benchmarks. Some benchmarks contain more images than a typical MLLM can process, so their inputs are truncated at test time (marked
\textsuperscript{\warnicon}).
\textbf{Ans.}: MC = multiple-choice, OE = open-ended; (T)/(I) = text/image answer candidates.
\textbf{CH}: cognitive hierarchy (tasks organized by ascending cognitive demand, e.g., perception $\to$ comparison $\to$ reasoning).
\textbf{UA}: unanswerable-question support.
\textbf{MT}: multi-turn evaluation.
Bold marks the maximum in each numeric column.}
\label{tab:benchmark_comparison}
\end{table*}
\section{M$^3$-Bench}
\label{sec:m3bench}

We build M$^3$-Bench to test whether MLLMs can read assembly manuals like humans. Rather than posing arbitrary questions, M$^3$-Bench is organized to \emph{mirror how a person reads a manual}: perceiving individual parts, comparing states across images, then reasoning over the full sequence. As summarized in Table~\ref{tab:benchmark_comparison}, M$^3$-Bench contains \textbf{23,422} QA pairs (14 task types, 73 sub-tasks) from \textbf{65} real-world manuals across three domains (IKEA, LEGO, Industrial), plus two protocols that a single-question format cannot cover: \textbf{5,081} \emph{unanswerable} questions, testing whether a model abstains rather than hallucinates, and \textbf{722} \emph{multi-turn} sessions, testing whether it retains context across turns. Unlike prior benchmarks, M$^3$-Bench is the only one to organize its tasks by a cognitive hierarchy while jointly supporting unanswerable and multi-turn evaluation, and it offers the finest sub-task granularity.


\subsection{Task Taxonomy}
\label{subsec:taxonomy}

M$^3$-Bench is organized along \textbf{three dimensions} and \textbf{three cognitive levels} (Figure~\ref{fig:overview}, middle). The dimensions span the semantic, spatial, and temporal content of a manual, while the levels capture increasing cognitive demand.

\vspace{2pt}\noindent\textbf{Three dimensions.}
\begin{itemize}[leftmargin=*,itemsep=1pt,topsep=2pt]
    \item \emph{Semantic}: textual labels, symbols, and part attributes.
    \item \emph{Spatial}: positions, orientations, and cross-view correspondences.
    \item \emph{Temporal}: action order, state transitions, and long-range dependencies.
\end{itemize}

\vspace{2pt}\noindent\textbf{Three levels.}
\begin{itemize}[leftmargin=*,itemsep=1pt,topsep=2pt]
    \item \emph{L1 Perception}: recognizing a target within an image.
    \item \emph{L2 Comparison}: relating information across images to detect changes or correspondences.
    \item \emph{L3 Reasoning}: inferring goals, missing steps, or global order over the entire assembly.
\end{itemize}

Crossing these axes yields \textbf{14 task types} (73 sub-tasks details see Appendix~\ref{app:task_details}) that probe distinct skills, from reading a part ID, to matching a component across views, to predicting the next assembly step.

\begin{figure}[htbp]
    \centering
    \includegraphics[width=\linewidth]{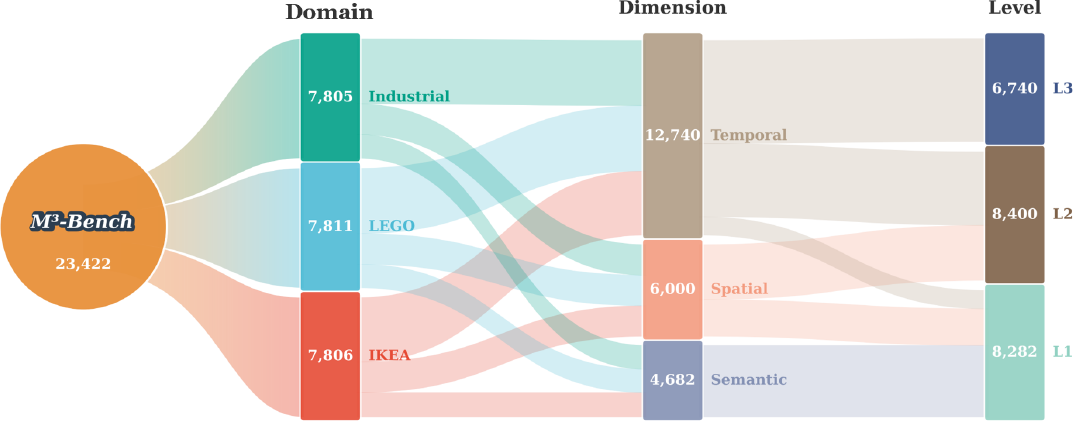}
     \caption{Sample distribution of M$^3$-Bench across domain, dimension, and cognitive level.}
    \label{fig:data_distribution}
\end{figure}

\subsection{Dataset}
\label{subsec:construction}

\paragraph{Data sources.}
We collect \textbf{65} manuals from three domains: IKEA furniture (27), LEGO sets (13), and industrial machinery (25). Each PDF is rendered to page images and, for certain tasks, segmented into component crops~\cite{kirillov2023segment} and masked to remove navigational cues (e.g., step numbers) that would leak answers.

\begin{figure*}[t]
    \centering
    \includegraphics[width=\linewidth]{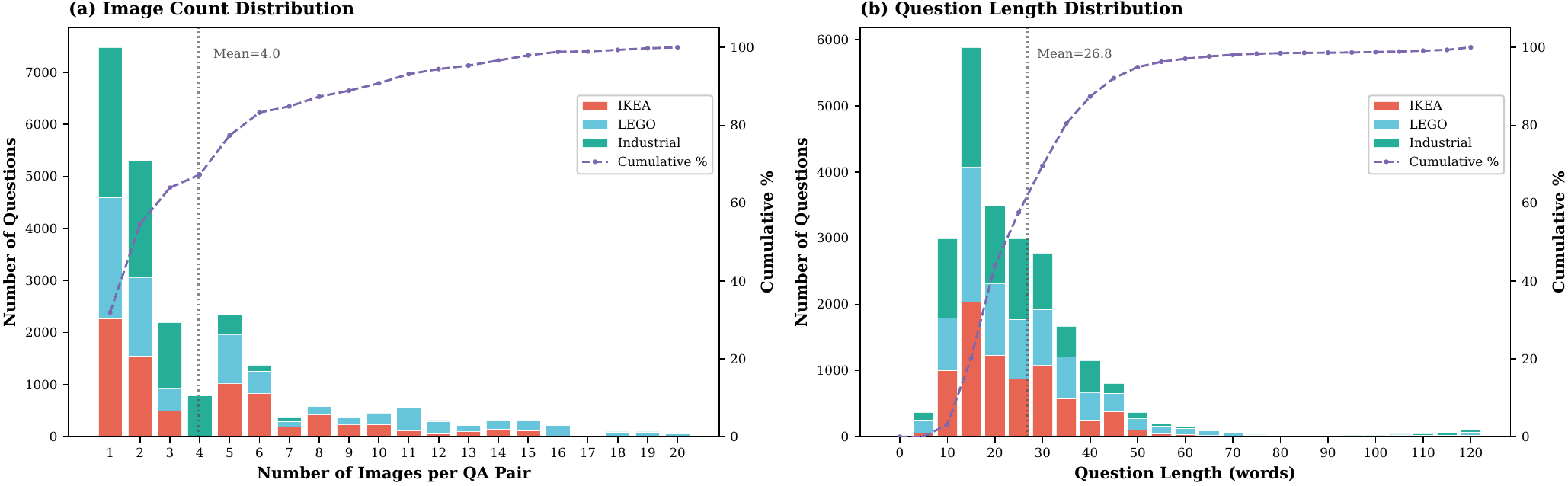}
    \caption{Distribution of image count per QA pair and question length (in words) across three domains.}
    \label{fig:img_count_dist}
\end{figure*}

\paragraph{Main QA.}
Gemini-3-Flash~\cite{google2025gemini3flash} drafts candidate questions from the page images, which pass a multi-stage quality-control pipeline and a 20\% human check. We include both multiple-choice (MC) and open-ended (OE) questions, testing a model on selecting the correct answer as well as generating a free-form one. The main set contains \textbf{23,422} QA pairs (82.7\% MC, 17.3\% OE), with balanced coverage across dimensions, levels, and domains (Figure~\ref{fig:data_distribution}). The per-domain distributions of image count and question length are shown in Figure~\ref{fig:img_count_dist}.

\paragraph{Unanswerable QA.}
To test whether a model abstains rather than fabricates an answer, we apply five perturbations (e.g., image swap, entity modification) to build \textbf{5,081} questions that cannot be answered from the given images. For example, a question may ask which tool a step uses, but we have swapped out the page that shows it. The images no longer contain the answer, so a model should abstain rather than guess. For MC items we add an explicit ``\emph{E. Cannot be answered}'' option and all five options are cyclically rotated; for OE items, a model is expected to state that the question cannot be answered.

\paragraph{Multi-turn QA.}
People reading a manual may forget earlier details over a long task, or let one early misreading cascade into later mistakes. Inspired by these, we build \textbf{722} multi-turn sessions in two forms. \emph{Independent} sessions ask diverse questions on a shared context with no inter-turn dependency, testing whether a model stays reliable as the dialogue grows longer. \emph{Chained} sessions make each turn build on previous answers, so an early error propagates, testing robustness to error accumulation.

Full construction procedures and prompt templates for all three QA are provided in Appendix~\ref{app:pipeline}, and further dataset statistics (raw collection and per-task breakdown) in Appendix
~\ref{app:ds}.

\newcommand{\best}[1]{\textbf{#1}}
\newcommand{\sbest}[1]{\underline{#1}}

\begin{table*}[!t]
\centering
\footnotesize
\setlength{\tabcolsep}{5pt}
\renewcommand{\arraystretch}{1.12}
\begin{tabular}{@{}l c ccc ccc@{}}
\toprule
\multirow{2}{*}{\textbf{Model}}
  & \multirow{2}{*}{\textbf{Overall}}
  & \multicolumn{3}{c}{\textbf{Question Type}}
  & \multicolumn{3}{c}{\textbf{Cognitive Level}} \\
\cmidrule(lr){3-5}\cmidrule(lr){6-8}
 & & \textbf{Acc.} & \textbf{Strict}$^\star$ & \textbf{Open-ended}
   & \textbf{L1} & \textbf{L2} & \textbf{L3} \\
\midrule
\rowcolor{zebragray}
\multicolumn{8}{l}{\textit{Closed-Source Models}} \\
GPT-5~\cite{openai2025gpt5} & \best{70.0} & \best{82.2} & \best{72.1} & \best{59.7} & \sbest{81.6} & \best{72.5} & \best{41.9} \\
Doubao-Seed-2.0-Lite~\cite{bytedance2026seed2} & \sbest{69.0} & \sbest{81.8} & \sbest{71.5} & \sbest{56.8} & \best{82.3} & \sbest{71.3} & 39.2 \\
Gemini-2.5-Pro-Thinking~\cite{google2025gemini25} & 65.4 & 81.6 & 68.0 & 53.3 & 80.3 & 65.3 & 38.3 \\
Seed-1.8~\cite{seed2026seed1} & 63.4 & 78.7 & 65.4 & 53.5 & 75.3 & 63.5 & \sbest{41.1} \\
GPT-5.4-nano~\cite{openai2025gpt5} & 62.5 & 79.2 & 64.6 & 52.5 & 77.5 & 62.2 & 32.1 \\
Qwen3-VL-235B~\cite{qwen2025qwen3vl} & 61.8 & 78.9 & 64.8 & 47.7 & 74.3 & 63.0 & 41.0 \\
Gemini-2.5-Flash~\cite{google2025gemini25} & 60.1 & 79.5 & 63.1 & 45.5 & 79.0 & 57.3 & 32.6 \\
Kimi-K2.5~\cite{moonshot2025kimik25} & 59.1 & 77.6 & 60.5 & 52.1 & 76.2 & 55.4 & 28.4 \\
Qwen2.5-VL-72B~\cite{bai2025qwen25vl} & 58.3 & 76.0 & 61.1 & 44.5 & 70.6 & 59.8 & 36.3 \\
Gemini-2.5-Pro~\cite{google2025gemini25} & 58.1 & 79.1 & 62.1 & 38.6 & 77.3 & 56.9 & 31.9 \\
Gemini-2.5-Flash-Thinking~\cite{google2025gemini25} & 57.4 & 78.0 & 60.3 & 43.2 & 78.1 & 51.9 & 32.0 \\
Gemini-1.5-Pro~\cite{geminiteam2024gemini15} & 52.8 & 73.6 & 54.6 & 43.9 & 67.1 & 52.6 & 22.6 \\
Gemini-2.0-Flash~\cite{google2025gemini20flash} & 48.8 & 71.9 & 50.1 & 42.7 & 63.6 & 45.8 & 21.9 \\
GPT-4o~\cite{openai2024gpt4o} & 34.9 & 61.8 & 32.7 & 45.1 & 41.2 & 30.1 & 15.1 \\
GPT-4o-mini~\cite{openai2024gpt4omini} & 31.0 & 57.4 & 30.1 & 35.1 & 43.2 & 26.9 & 0.1 \\
\midrule
\rowcolor{zebragray}
\multicolumn{8}{l}{\textit{Open-Source Models}} \\
InternVL2.5-8B~\cite{chen2024internvl2_5} & \best{48.7} & \best{69.1} & \best{51.1} & \sbest{37.1} & \sbest{58.3} & \best{54.2} & \best{19.9} \\
Qwen2.5-VL-7B~\cite{bai2025qwen25vl} & \sbest{47.4} & \sbest{66.0} & \sbest{49.4} & \best{37.9} & \best{64.5} & \sbest{48.7} & 4.7 \\
InternVL2.5-4B~\cite{chen2024internvl2_5} & 44.0 & 64.9 & 46.3 & 33.2 & 55.3 & 46.9 & \sbest{16.6} \\
InternVL3-8B~\cite{zhu2025internvl3} & 44.0 & 65.9 & 45.9 & 34.8 & 55.4 & 47.8 & 10.7 \\
Qwen2.5-VL-3B~\cite{bai2025qwen25vl} & 40.5 & 60.0 & 42.6 & 30.2 & 58.0 & 41.0 & 0.8 \\
MiniCPM-V-2.6~\cite{yao2024minicpmv} & 38.8 & 61.4 & 39.9 & 33.4 & 52.7 & 38.9 & 3.6 \\
Phi-4-Multimodal~\cite{abouelenin2025phi4mm} & 38.2 & 61.8 & 40.7 & 26.4 & 54.0 & 40.7 & 0.1 \\
InternVL3-2B~\cite{zhu2025internvl3} & 36.7 & 59.7 & 38.3 & 28.8 & 49.3 & 38.6 & 3.7 \\
Phi-3.5-Vision~\cite{abdin2024phi3} & 35.3 & 56.5 & 36.2 & 31.2 & 45.2 & 38.4 & 0.0 \\
IDEFICS3-8B-LLaMA3~\cite{laurencon2024idefics3} & 32.6 & 55.6 & 32.5 & 33.2 & 43.3 & 32.3 & 0.1 \\
IDEFICS2-8B~\cite{laurencon2024idefics2} & 29.6 & 49.2 & 29.5 & 30.0 & 41.7 & 26.9 & 0.1 \\
mPLUG-Owl3-7B~\cite{ye2024mplugowl3} & 29.0 & 53.3 & 29.4 & 26.9 & 39.1 & 29.1 & 0.3 \\
SmolVLM2-2.2B~\cite{marafioti2025smolvlm} & 28.4 & 52.9 & 28.4 & 28.3 & 38.0 & 28.0 & 0.1 \\
LLaVA-NeXT-Interleave-7B~\cite{li2024llavainterleave} & 26.4 & 56.0 & 26.3 & 26.8 & 34.5 & 26.4 & 1.0 \\
LLaVA-OneVision-7B~\cite{li2024llavaonevision} & 26.0 & 51.0 & 26.0 & 26.2 & 38.0 & 22.5 & 0.2 \\
Mantis-8B~\cite{jiang2024mantis} & 23.8 & 49.0 & 23.8 & 23.6 & 29.5 & 24.4 & 4.6 \\
LLaMA-3.2-11B-Vision~\cite{grattafiori2024llama3} & 23.3 & 53.9 & 21.4 & 32.4 & 40.7 & 9.2 & 0.1 \\
LLaVA-1.6-Vicuna-7B~\cite{liu2024llavanext} & 21.0 & 49.4 & 19.6 & 27.6 & 31.2 & 14.5 & 0.0 \\
\bottomrule
\end{tabular}
\caption{%
  Main results on \textbf{M$^3$-Bench} (\%).
  \textbf{Overall}: score averaged over all questions, i.e., MC-Strict and Open-ended weighted by their share of the benchmark (82.7\% MC, 17.3\% OE).
  \textbf{Acc.}: standard single-pass MC accuracy; \textbf{Strict}$^\star$: CircularEval-Strict~\cite{liu2024mmbench}, the Acc.--Strict gap reflecting position bias.
  \textbf{Open-ended}: LLM-judged score on open-ended questions.
  \textbf{L1}/\textbf{L2}/\textbf{L3}: Perception / Comparison / Reasoning scores (under Strict$^\star$).
  \textbf{Bold} / \underline{underline}: best / second-best per group.%
}
\label{tab:main_results}
\end{table*}

\begin{figure*}[!ht]
  \centering
  \includegraphics[width=\linewidth]{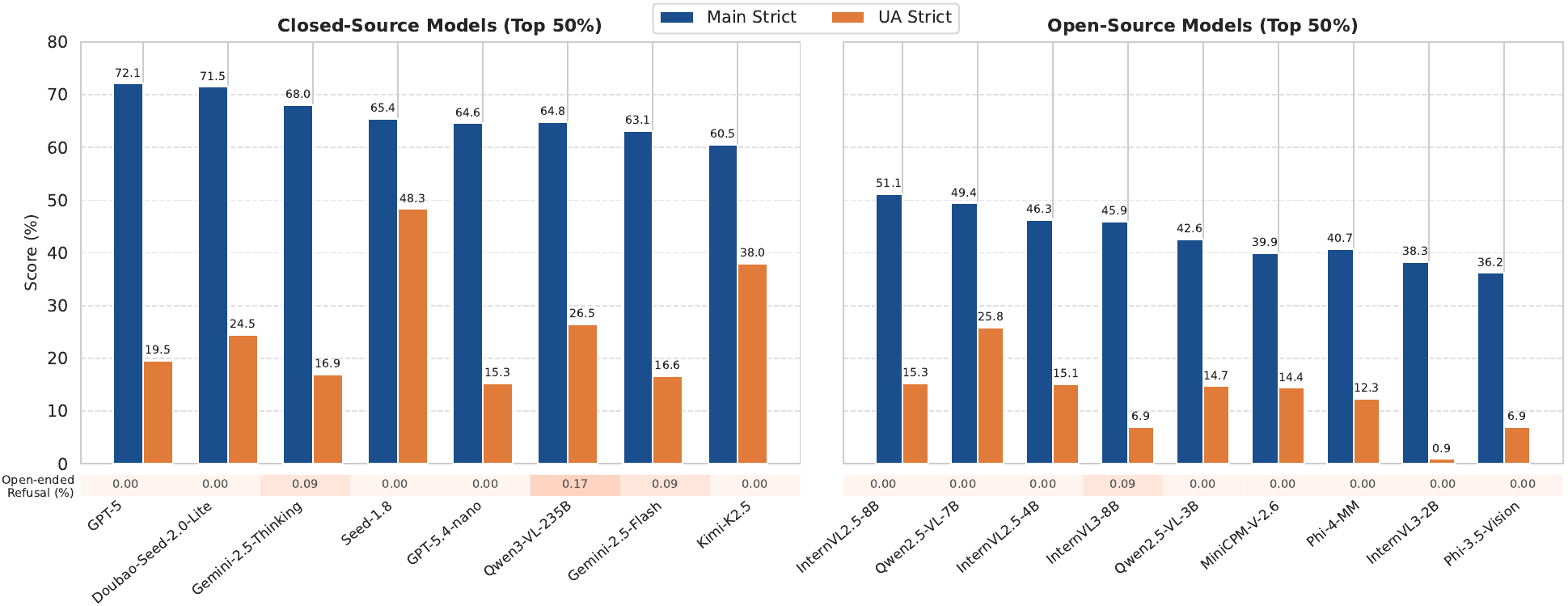}
  \caption{%
  Comparison of \textbf{Main-Strict} and \textbf{UA-Strict} scores for the top-50\%
  closed-source (left) and open-source (right) models on M$^3$-Bench.
  UA-Strict measures whether a model correctly recognizes unanswerable questions
  (MC: select ``E.\ Cannot be answered''; open-ended: refuse to answer).
  The heatmap row shows the open-ended refusal rate (\%).
}

  \label{fig:ua_bar}
\end{figure*}

\section{Experiments}
\subsection{Experimental Setup}
\paragraph{Models.}
We evaluate 15 closed-source and 18 open-source MLLMs spanning diverse families and scales, all in a zero-shot setting. The model list and inference configurations are in 
Appendices~\ref{app:model_details} and~\ref{app:infer_config}.

\paragraph{Metrics.}
For MC questions we report single-pass accuracy (\textbf{Acc.}) and \textbf{CircularEval-Strict} (\textbf{Strict}$^\star$)~\cite{liu2024mmbench}, which re-asks each question under four cyclic option rotations and credits it only if every permutation is answered correctly, thus removing position bias. Open-ended answers are scored by an LLM judge for semantic correctness against the reference answer. \textbf{Overall} aggregates the MC-Strict and open-ended scores, weighted by their share of the benchmark. Full protocols and prompts are in Appendix
~\ref{app:eval_protocol}.
\subsection{Main QA Evaluation}

Table~\ref{tab:main_results} reports the main results; per-domain and per-dimension breakdowns are in Appendix~\ref{app:main_results}. We highlight three findings.
\textbf{The three cognitive levels form a real difficulty gradient.} Every one of the 33 models scores L1 $\geq$ L2 $\geq$ L3 without exception (e.g., GPT-5 81.6 / 72.5 / 41.9; InternVL2.5-8B 58.3 / 54.2 / 19.9). The L1-to-L3 drop exceeds 30pp on almost all models (mean $\sim$41pp), regardless of whether they are closed- or open-source. This ordering mirrors the way people read a manual, easy to perceive, harder to compare, hardest to reason over the whole, confirming that our cognitive hierarchy tracks genuine difficulty rather than arbitrary labeling.

\textbf{L3 Reasoning is where most models break down entirely.} Even the best models reach only about 42 on L3 (GPT-5 41.9, Seed-1.8 41.1, Qwen3-VL-235B 41.0), and the strongest open-source model reaches just 19.9 (InternVL2.5-8B). On 12 of the 33 models, L3 falls to $\leq$1.0, spanning 11 open-source models and even one closed-source model, GPT-4o-mini, at 0.1. L3 is thus the most discriminative part of M$^3$-Bench and its clearest headroom. What most models lack is reasoning over an entire assembly sequence, which stronger single-image perception cannot recover.

\textbf{Position bias severely inflates multiple-choice scores.} Comparing Acc. with Strict$^\star$ shows that every model scores lower once options are permuted, and unevenly so: the gap is about 15pp for strong models but 25pp or more for weak ones (e.g., GPT-4o 61.8 vs.\ 32.7; LLaMA-3.2-11B-Vision 53.9 vs.\ 21.4). The bias is large enough to overturn the usual expectation that multiple-choice is easier than open-ended: on seven models the open-ended score exceeds the Strict$^\star$ score (e.g., GPT-4o 45.1 vs.\ 32.7; LLaMA-3.2-11B-Vision 32.4 vs.\ 21.4), because Strict$^\star$ penalizes their reliance on option position while open-ended questions offer no positions to exploit. Single-pass accuracy over-states every model, so position-robust protocols like Strict$^\star$ should be the default for multi-image benchmarks.

\subsection{Unanswerable QA Evaluation}

Figure~\ref{fig:ua_bar} compares each model's Main-Strict and UA-Strict scores, with a per-perturbation breakdown for all 33 models in Appendix~\ref{app:ua_results}. We highlight two findings.
\textbf{Answering well does not imply knowing when to abstain.} The UA-Strict ranking diverges sharply from the Main-Strict ranking: GPT-5 leads the main set (72.1) yet reaches only 19.5 on UA-Strict, whereas Seed-1.8, fourth on the main set (65.4), leads UA-Strict at 48.3, over twice GPT-5's score. The same split appears among open-source models, where the strongest on the main set (InternVL2.5-8B) is not the strongest at abstaining. Recognizing unanswerability is thus a distinct skill. Current training, focused on answer correctness, largely overlooks it.

\textbf{Models almost never abstain on open-ended questions.} On unanswerable MC questions, models can at least select the ``cannot be answered'' option, but on open-ended one, they must state so explicitly. Their refusal rate is at most 0.17\% and zero for most models (heatmap in Figure~\ref{fig:ua_bar}): they fabricate an answer instead of declining.

\begin{table}[t]
\centering
\footnotesize
\setlength{\tabcolsep}{3.5pt}
\renewcommand{\arraystretch}{1.12}
\begin{tabular}{@{}l ccc@{}}
\toprule
\textbf{Model} & \textbf{CA} & \textbf{TC} & \textbf{CR} \\
\midrule
\rowcolor{zebragray}
\multicolumn{4}{l}{\textit{Closed-Source}} \\
GPT-5                    & \best{71.6} & \best{11.1} & 39.4 \\
Doubao-Seed-2.0-Lite     & 71.4        & \best{11.1} & \best{40.2} \\
Seed-1.8                 & 70.4        & 10.1        & 38.9 \\
GPT-4o                   & 65.0        & 4.9         & 29.3 \\
Gemini-2.5-Flash         & 59.9        & 3.1         & 27.2 \\
\midrule
\rowcolor{zebragray}
\multicolumn{4}{l}{\textit{Open-Source}} \\
InternVL3-8B             & \best{48.2} & \best{1.1}  & \best{16.1} \\
Qwen2.5-VL-7B            & 48.0        & 0.7         & 14.4 \\
InternVL2.5-8B           & 47.4        & 0.7         & 14.4 \\
Qwen2.5-VL-3B            & 39.3        & 0.3         & 11.8 \\
LLaVA-1.6-Vicuna-7B      & 28.8        & 0.0         & 2.5  \\
\bottomrule
\end{tabular}
\caption{%
  Multi-turn results on M$^3$-Bench (representative models; \%).
  \textbf{CA}: mean turn-level score;
  \textbf{TC}: fraction of sessions in which every turn is correct;
  \textbf{CR}: the rate at which a correct turn is followed by another correct turn (Chained sessions).
  Full results are in Appendix~\ref{app:mt_results}.
}
\label{tab:mt_results}
\end{table}

\subsection{Multi-Turn Evaluation}

Table~\ref{tab:mt_results} reports multi-turn results under three metrics: \textbf{Conversation Accuracy (CA)}, the mean score across turns; \textbf{Task Completion (TC)}, the fraction of sessions with every turn correct; and \textbf{Chain Retention (CR)}, the fraction of turns answered correctly given that the previous turn was also correct.

\textbf{Per-turn competence does not add up to a correct session.} Even the strongest model handles the average turn yet rarely completes a whole session: GPT-5 reaches a CA of 71.6 but a TC of only 11.1, and every open-source model falls at or below 1.1, reaching 0 for LLaVA-1.6-Vicuna-7B. This gap matters because assembly is all-or-nothing: a manual is read in order to build a real object, and a single wrong step leaves it unbuilt regardless of how many other steps were right. TC, not CA, is therefore the metric that reflects whether a model could actually see a manual-reading task through to a finished physical result.

\textbf{Sustaining correctness across chained turns remains difficult.} In a Chained session, later questions build on entities, relations,
or conclusions established in earlier turns, so a wrong answer becomes faulty context for everything that follows. Even after answering one turn correctly, models frequently fail the next: CR is only about 39--40 for the strongest closed-source models, 14--16 for the strongest open-source ones, and 2.5 for LLaVA-1.6-Vicuna-7B. Just as a person who misreads one early step builds the rest of a manual wrong, a model's early error may sow the seeds of further mistakes. The core difficulty is not answering any single turn, but keeping the whole chain correct.



\subsection{Impact of Image Layout}

\begin{figure}[t]
  \centering
  \includegraphics[width=\linewidth]{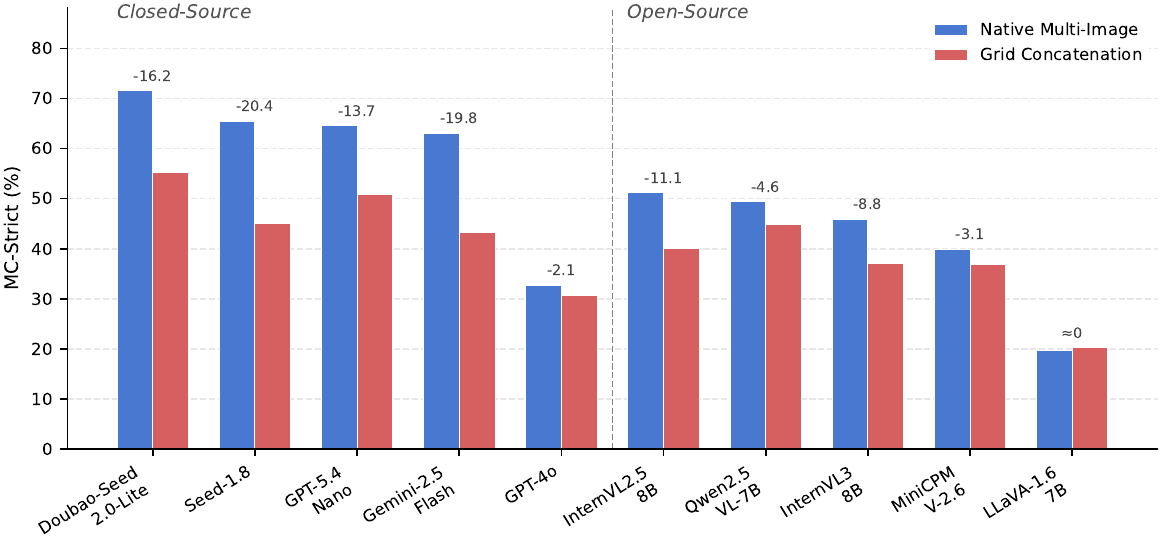}
  \caption{%
   MC-Strict accuracy under native multi-image input versus forced grid concatenation.
  }
  \label{fig:grid_ablation}
\end{figure}

\textbf{Grid concatenation erases most of a strong model's multi-image advantage.} Many APIs flatten a list of images into a single grid before sending it to the model. Figure~\ref{fig:grid_ablation} compares this forced grid layout with the native multi-image input used in our main evaluation: models that score highest under native input lose about 20pp of MC-Strict accuracy under the grid (Seed-1.8 $-$20.4pp, Gemini-2.5-Flash $-$19.8pp), while others change little (GPT-4o $-$2.1pp). The models that gain most from native multi-image input are also those that lose most when it is removed, indicating that a frontier model's multi-image ability depends on receiving images natively rather than as a grid.
    
\subsection{Data Contamination Analysis}
\begin{figure}[t]
    \centering
    \includegraphics[width=\linewidth]{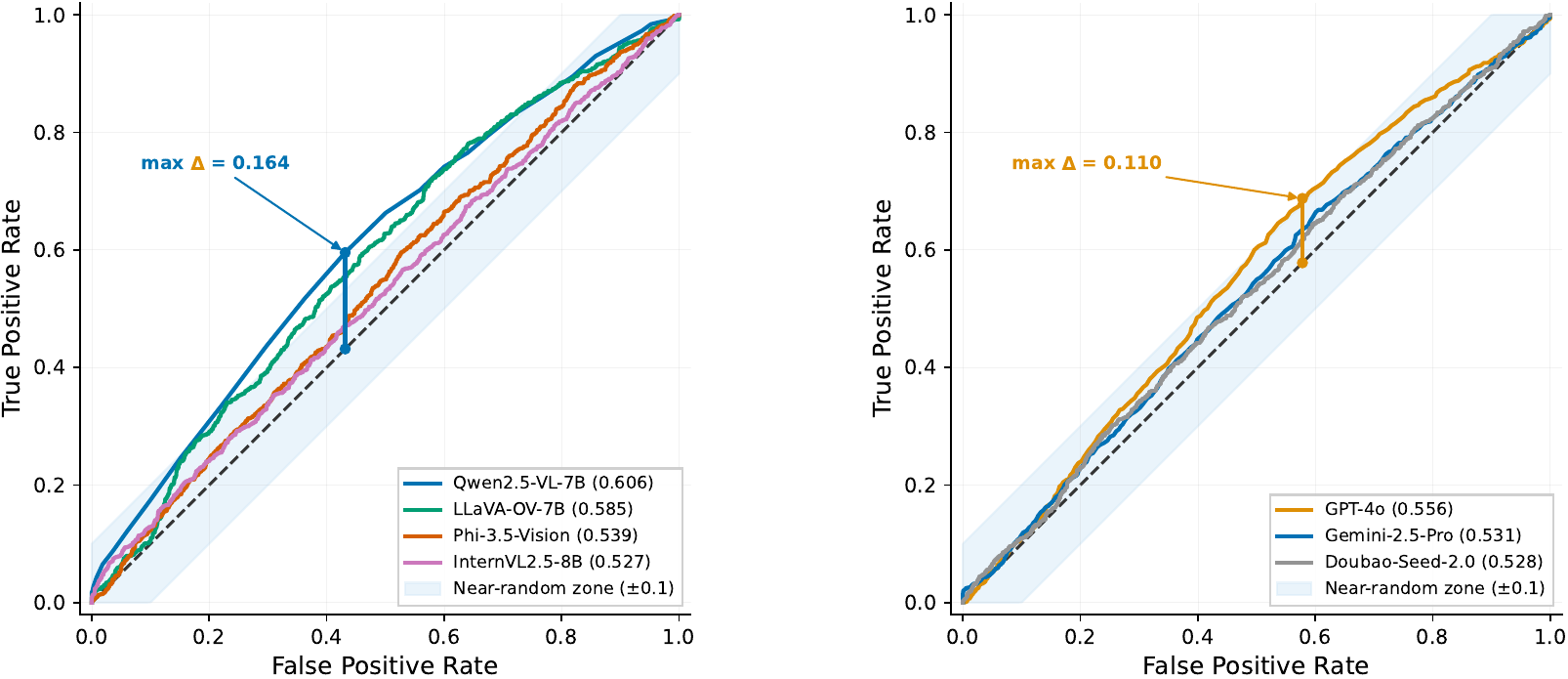}
    \caption{ROC curves testing whether a model has seen our benchmark images during training. \textbf{Left}: open-source models; \textbf{right}: close-source models. A curve on the diagonal means the test cannot distinguish images the model was trained on from ones it was not.}
    \label{fig:mia_roc}
\end{figure}
\begin{figure*}[!t]
  \centering
  \includegraphics[width=\linewidth]{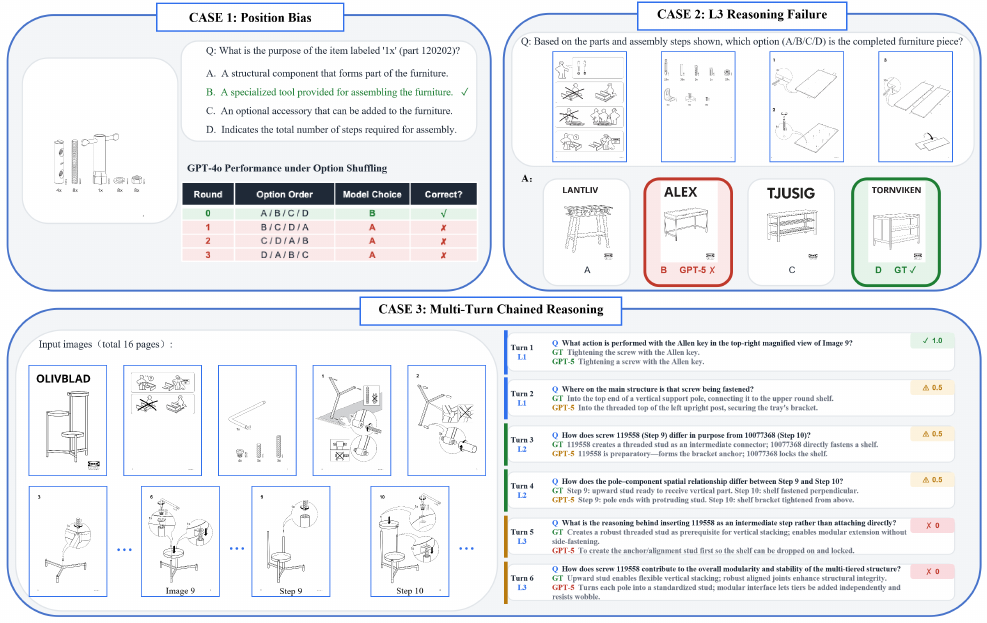}
  \caption{%
  Three representative failure cases.
  \textbf{Case~1}: Position bias under option shuffling (GPT-4o).
  \textbf{Case~2}: L3 reasoning failure on product identification (GPT-5).
  \textbf{Case~3}: Error propagation in a 6-turn chained conversation (GPT-5).%
}
  \label{fig:case_study}
\end{figure*}
\textbf{No detectable contamination.}
A critical concern for any benchmark is data contamination.
Therefore, we conduct a Membership Inference Attack (MIA)~\cite{li2024membership}.
An MIA tests whether a model treats an original image as more familiar than a corrupted version of it; a model that memorized the image would, whereas one that never saw it would not. We apply this to open-source models, where output probabilities are available (grey-box), and to close-source models through their outputs alone (black-box); setup details are in Appendix~\ref{app:mia}. As the ROC curves in Figure~\ref{fig:mia_roc} show, across all models the test performs little better than random guessing, with every AUC close to 0.5 (0.53--0.61). It cannot tell an original benchmark image apart from a corrupted version, so the images show no sign of having been memorized during training.

\subsection{Case Study}

Figure~\ref{fig:case_study} traces three representative failures through the models' actual answers: reliance on option order rather than the manual (Case~1), silhouette matching in place of step-level reasoning (Case~2), and error propagation across a multi-turn session (Case~3).

\textbf{Answers hinge on option order, not the manual (Case~1).} Asked to identify the purpose of a labeled part, GPT-4o answers correctly when the right choice sits at position B, but shuffling that same content to a different slot flips its answer: it locks onto a fixed option letter instead of reading the page. This is exactly the gap that Strict$^\star$ is built to expose.

\textbf{Silhouette wins over structure (Case~2).} Given the parts list and assembly steps, the model must decide which of four finished products they build. Three of the four candidates share the same low-console silhouette, so the decision cannot be made from overall shape; it rests on structural evidence in the steps, where the part counts and the two long boards mounted on ten shelf supports assemble an open two-shelf console (D, the ground truth). GPT-5 instead picks the drawer desk (B), a product whose outline resembles the target but which the steps never build. The model matches the gestalt of a finished piece rather than reasoning over what the procedure actually produces, the kind of full-sequence integration L3 demands.

\textbf{One early slip corrupts the rest (Case~3).} In a 6-turn chained session, GPT-5 reads the Allen-key action correctly (Turn~1), but at Turn~2 misidentifies what the screw fastens, binding it to a tray bracket rather than the round shelf. It then carries that wrong referent forward: the L2 comparison turns inherit it and score 0.5, and the two closing L3 reasoning turns, now built on a mistaken premise, collapse to 0. The score decays steadily from 1.0 to 0 across the chain. As the CR metric captures, the difficulty is keeping the chain aligned once an early referent is wrong.

\section{Conclusion}
We introduced M$^3$-Bench, a benchmark that asks whether MLLMs can read assembly manuals the way humans do. It organizes 23,422 questions by three cognitive dimensions and three levels. Evaluating 33 models, we find that reading manuals like humans remains far from solved. Accuracy falls sharply from perception to reasoning and collapses on long-sequence reasoning. Because a manual is meant not only to be read but carried out, we hope M$^3$-Bench serves as a step toward MLLMs that can understand procedures well enough to act on them in the physical world.


\section*{Acknowledgments}

This work was supported by the National Natural Science Foundation
of China (Grant No.~92467204) and the Shenzhen Major Undertaking
Plan (Grant No.~CJGJZD20240729141702003).

\bibliography{aaai2026}

@inproceedings{ICLR2026_d676c05a,
 author = {Li, Fuhao and Song, Wenxuan and Zhao, Han and Wang, Jingbo and Ding, Pengxiang and Wang, Donglin and ZENG, Long and Li, Haoang},
 booktitle = {International Conference on Learning Representations},
 editor = {C. Vondrick and B. Hariharan and C. Raffel and L. Pinto and D. Yang and A. Faust},
 pages = {132324--132345},
 title = {Spatial Forcing: Implicit Spatial Representation Alignment for Vision-language-action Model},
 url = {https://proceedings.iclr.cc/paper_files/paper/2026/file/d676c05a8fb93ad9231508d95567c498-Paper-Conference.pdf},
 volume = {2026},
 year = {2026}
}

@article{JIANG2026103923,
title = {Prompt2Act: Mapping prompts into sequence of robotic actions with large foundation models},
journal = {Information Fusion},
volume = {127},
pages = {103923},
year = {2026},
issn = {1566-2535},
doi = {https://doi.org/10.1016/j.inffus.2025.103923},
url = {https://www.sciencedirect.com/science/article/pii/S1566253525009856},
author = {Maowei Jiang and Qi Wang and Hongfeng Ai and Zhiyong Dong and Yusong Hu and Ao Liang and Yifan Wang and Ruiqi Li and Quangao Liu and Moquan Chen and Peter Búš and Long Zeng}
}

@INPROCEEDINGS{10611489,
  author={Tang, Yi-Fan and Tai, Cong and Chen, Fang-Xing and Zhang, Wan-Ting and Zhang, Tao and Liu, Xue-Ping and Liu, Yong-Jin and Zeng, Long},
  booktitle={2024 IEEE International Conference on Robotics and Automation (ICRA)}, 
  title={Mobile Robot Oriented Large-Scale Indoor Dataset for Dynamic Scene Understanding}, 
  year={2024},
  volume={},
  number={},
  pages={613-620},
  doi={10.1109/ICRA57147.2024.10611489}}

@misc{li2024thudlargescaledynamicindoor,
      title={THUD++: Large-Scale Dynamic Indoor Scene Dataset and Benchmark for Mobile Robots}, 
      author={Zeshun Li and Fuhao Li and Wanting Zhang and Zijie Zheng and Xueping Liu and Yongjin Liu and Long Zeng},
      year={2024},
      eprint={2412.08096},
      archivePrefix={arXiv},
      primaryClass={cs.RO},
      url={https://arxiv.org/abs/2412.08096}, 
}

@article{zhang2026assemplanner,
  title={AssemPlanner: A Multi-Agent Based Task Planning Framework for Flexible Assembly System},
  author={Zhang, Chenhao and Xu, Zhaobo and Yang, Yongbo and Feng, Pingfa and Zeng, Long},
  journal={arXiv preprint arXiv:2605.08831},
  year={2026}
}

@article{zheng2025assemmate,
  title={AssemMate: Graph-Based LLM for Robotic Assembly Assistance},
  author={Zheng, Qi and Zhang, Chaoran and Liang, Zijian and Lin, EnTe and Cui, Shubo and Xie, Qinghongbing and Xu, Zhaobo and Zeng, Long},
  journal={arXiv preprint arXiv:2509.11617},
  year={2025}
}

@article{zhang2026embodied,
  title={Embodied intelligent industrial robotics: Framework and techniques},
  author={Zhang, Chaoran and Xu, Zhaobo and Xie, Qinghongbing and Hou, Jinliang and Feng, Pingfa and Zeng, Long},
  journal={Journal of Manufacturing Systems},
  volume={88},
  pages={158--189},
  year={2026},
  publisher={Elsevier}
}

@article{zador2023catalyzing,
  title={Catalyzing next-generation artificial intelligence through neuroai},
  author={Zador, Anthony and Escola, Sean and Richards, Blake and {\"O}lveczky, Bence and Bengio, Yoshua and Boahen, Kwabena and Botvinick, Matthew and Chklovskii, Dmitri and Churchland, Anne and Clopath, Claudia and others},
  journal={Nature communications},
  volume={14},
  number={1},
  pages={1597},
  year={2023},
  publisher={Nature Publishing Group UK London}
}

@article{driess2023palme,
  title={PALM-E: An Embodied Multimodal Language Model},
  author={Driess, Danny and Xia, Fei and Sajjadi, Mehdi S. M. and Lynch, Corey and Chowdhery, Aakanksha and Ichter, Brian and Wahid, Ayzaan and Tompson, Jonathan and Vuong, Quan and Yu, Tianhe and Huang, Wenlong and Chebotar, Yevgen and Sermanet, Pierre and Duckworth, Daniel and Levine, Sergey and Vanhoucke, Vincent and Hausman, Karol and Toussaint, Marc and Greff, Klaus and Zeng, Andy and Mordatch, Igor and Florence, Pete},
  journal={arXiv preprint arXiv:2303.03378},
  year={2023},
  url={https://doi.org/10.48550/arXiv.2303.03378}
}

@article{tenenbaum2011grow,
  title={How to grow a mind: Statistics, structure, and abstraction},
  author={Tenenbaum, Joshua B and Kemp, Charles and Griffiths, Thomas L and Goodman, Noah D},
  journal={science},
  volume={331},
  number={6022},
  pages={1279--1285},
  year={2011},
  publisher={American Association for the Advancement of Science}
}

@article{lake2017building,
  title={Building machines that learn and think like people},
  author={Lake, Brenden M and Ullman, Tomer D and Tenenbaum, Joshua B and Gershman, Samuel J},
  journal={Behavioral and brain sciences},
  volume={40},
  pages={e253},
  year={2017},
  publisher={Cambridge University Press}
}

@article{li2024membership,
  title={Membership inference attacks against large vision-language models},
  author={Li, Zhan and Wu, Yongtao and Chen, Yihang and Tonin, Francesco and Abad Rocamora, Elias and Cevher, Volkan},
  journal={Advances in Neural Information Processing Systems},
  volume={37},
  pages={98645--98674},
  year={2024}
}

@article{chen2024internvl2_5,
  title     = {Expanding Performance Boundaries of Open-Source Multimodal Models
               with Model, Data, and Test-Time Scaling},
  author    = {Chen, Zhe and Wang, Weiyun and Cao, Yue and Liu, Yangzhou
               and Gao, Zhangwei and Cui, Erfei and others},
  journal   = {arXiv preprint arXiv:2412.05271},
  year      = {2024}
}

@article{zhu2025internvl3,
  title     = {{InternVL3}: Exploring Advanced Training and Test-Time Recipes
               for Open-Source Multimodal Models},
  author    = {Zhu, Jinguo and Wang, Weiyun and Chen, Zhe and Liu, Zhaoyang
               and Ye, Shenglong and Gu, Lixin and others},
  journal   = {arXiv preprint arXiv:2504.10479},
  year      = {2025}
}

@article{bai2025qwen25vl,
  title     = {Qwen2.5-VL Technical Report},
  author    = {Bai, Shuai and Chen, Keqin and Liu, Xuejing and Wang, Jialin
               and Ge, Wenbin and Song, Sibo and others},
  journal   = {arXiv preprint arXiv:2502.13923},
  year      = {2025}
}

@article{yao2024minicpmv,
  title     = {{MiniCPM-V}: A GPT-4V Level {MLLM} on Your Phone},
  author    = {Yao, Yuan and Yu, Tianyu and Zhang, Ao and Wang, Chongyi
               and Cui, Junbo and Zhu, Hongji and others},
  journal   = {arXiv preprint arXiv:2408.01800},
  year      = {2024}
}

@article{abdin2024phi3,
  title     = {Phi-3 Technical Report: A Highly Capable Language Model
               Locally on Your Phone},
  author    = {Abdin, Marah and Aneja, Jyoti and Awadalla, Hany
               and Awadallah, Ahmed and Awan, Ammar Ahmad and Bach, Nguyen
               and others},
  journal   = {arXiv preprint arXiv:2404.14219},
  year      = {2024}
}

@article{abouelenin2025phi4mm,
  title     = {Phi-4-Mini Technical Report: Compact yet Powerful Multimodal
               Language Models via Mixture-of-{LoRA}s},
  author    = {Abouelenin, Abdelrahman and Ashfaq, Atabak and Atkinson, Adam
               and Awadalla, Hany and Bach, Nguyen and Bao, Jianmin
               and others},
  journal   = {arXiv preprint arXiv:2503.01743},
  year      = {2025}
}

@article{laurencon2024idefics3,
  title     = {Building and Better Understanding Vision-Language Models:
               Insights and Future Directions},
  author    = {Lauren{\c{c}}on, Hugo and Marafioti, Andr{\'e}s
               and Sanh, Victor and Tronchon, L{\'e}o},
  journal   = {arXiv preprint arXiv:2408.12637},
  year      = {2024}
}

@inproceedings{laurencon2024idefics2,
  title     = {What Matters when Building Vision-Language Models?},
  author    = {Lauren{\c{c}}on, Hugo and Tronchon, L{\'e}o
               and Cord, Matthieu and Sanh, Victor},
  booktitle = {Advances in Neural Information Processing Systems},
  year      = {2024}
}

@inproceedings{ye2024mplugowl3,
  title     = {{mPLUG-Owl3}: Towards Long Image-Sequence Understanding
               in Multi-Modal Large Language Models},
  author    = {Ye, Jiabo and Xu, Haiyang and Liu, Haowei and Hu, Anwen
               and Yan, Ming and Qian, Qi and Zhang, Ji and Huang, Fei
               and Zhou, Jingren},
  booktitle = {International Conference on Learning Representations},
  year      = {2025}
}

@article{marafioti2025smolvlm,
  title     = {{SmolVLM}: Redefining Small and Efficient Multimodal Models},
  author    = {Marafioti, Andr{\'e}s and Zohar, Orr and Farr{\'e}, Miquel
               and Noyan, Merve and Bakouch, Elie and Cuenca, Pedro
               and others},
  journal   = {arXiv preprint arXiv:2504.05299},
  year      = {2025}
}

@article{li2024llavaonevision,
  title     = {{LLaVA-OneVision}: Easy Visual Task Transfer},
  author    = {Li, Bo and Zhang, Yuanhan and Guo, Dong and Zhang, Renrui
               and Li, Feng and Zhang, Hao and Zhang, Kaichen
               and Zhang, Peiyuan and Li, Yanwei and Liu, Ziwei
               and Li, Chunyuan},
  journal   = {Transactions on Machine Learning Research},
  year      = {2024}
}

@article{li2024llavainterleave,
  title     = {{LLaVA-NeXT-Interleave}: Tackling Multi-image, Video, and 3D
               in Large Multimodal Models},
  author    = {Li, Feng and Zhang, Renrui and Zhang, Hao and Zhang, Yuanhan
               and Li, Bo and Li, Wei and Ma, Zejun and Li, Chunyuan},
  journal   = {arXiv preprint arXiv:2407.07895},
  year      = {2024}
}

@article{jiang2024mantis,
  title     = {{MANTIS}: Interleaved Multi-Image Instruction Tuning},
  author    = {Jiang, Dongfu and He, Xuan and Zeng, Huaye and Wei, Cong
               and Ku, Max and Liu, Qian and Chen, Wenhu},
  journal   = {Transactions on Machine Learning Research},
  year      = {2024}
}

@article{grattafiori2024llama3,
  title     = {The {Llama} 3 Herd of Models},
  author    = {Grattafiori, Aaron and Dubey, Abhimanyu and Jauhri, Abhinav
               and Pandey, Abhinav and Kadian, Abhishek and Al-Dahle, Ahmad
               and others},
  journal   = {arXiv preprint arXiv:2407.21783},
  year      = {2024}
}

@misc{liu2024llavanext,
  title     = {{LLaVA-NeXT}: Improved Reasoning, {OCR}, and World Knowledge},
  author    = {Liu, Haotian and Li, Chunyuan and Li, Yuheng and Li, Bo
               and Zhang, Yuanhan and Shen, Sheng and Lee, Yong Jae},
  howpublished = {\url{https://llava-vl.github.io/blog/2024-01-30-llava-next}},
  year      = {2024}
}

@misc{openai2024gpt4o,
  title        = {{GPT-4o} System Card},
  author       = {{OpenAI}},
  howpublished = {\url{https://openai.com/index/gpt-4o-system-card}},
  year         = {2024}
}

@misc{openai2024gpt4omini,
  title        = {{GPT-4o} mini: Advancing Cost-Efficient Intelligence},
  author       = {{OpenAI}},
  howpublished = {\url{https://openai.com/index/gpt-4o-mini-advancing-cost-efficient-intelligence}},
  year         = {2024}
}

@misc{openai2025gpt5,
  title        = {{GPT-5} System Card},
  author       = {{OpenAI}},
  howpublished = {\url{https://openai.com/index/gpt-5-system-card}},
  year         = {2025}
}

@article{geminiteam2024gemini15,
  title     = {Gemini 1.5: Unlocking Multimodal Understanding Across Millions
               of Tokens of Context},
  author    = {Reid, Machel and Savinov, Nikolay and Teplyashin, Denis
               and Lepikhin, Dmitry and Lillicrap, Timothy
               and Alayrac, Jean-Baptiste and Soricut, Radu
               and Lazaridou, Angeliki and Firat, Orhan and others},
  journal   = {arXiv preprint arXiv:2403.05530},
  year      = {2024}
}

@misc{google2025gemini20flash,
  title        = {Gemini 2.0 Flash},
  author       = {{Google DeepMind}},
  howpublished = {\url{https://deepmind.google/technologies/gemini/flash}},
  year         = {2025}
}

@misc{google2025gemini25,
  title        = {Gemini 2.5: Our Most Intelligent Models},
  author       = {{Google DeepMind}},
  howpublished = {\url{https://deepmind.google/technologies/gemini/gemini-2-5}},
  year         = {2025}
}

@misc{qwen2025qwen3vl,
  title        = {Qwen3-VL},
  author       = {{Qwen Team, Alibaba}},
  howpublished = {\url{https://qwenlm.github.io/blog/qwen3-vl}},
  year         = {2025}
}

@misc{moonshot2025kimik25,
  title        = {Kimi K2.5},
  author       = {{Moonshot AI}},
  howpublished = {\url{https://moonshotai.github.io/Kimi-K2.5}},
  year         = {2025}
}

@article{seed2026seed1,
  title={Seed1. 8 model card: Towards generalized real-world agency},
  author={Seed, Bytedance},
  journal={arXiv preprint arXiv:2603.20633},
  year={2026}
}

@misc{bytedance2026seed2,
  title={Seed2.0 Model Card: Towards Intelligence Frontier for Real-World Complexity},
  author={{ByteDance Seed Team}},
  year={2026},
  url={https://seed.bytedance.com/zh/seed2}
}

@inproceedings{kirillov2023segment,
  title={Segment anything},
  author={Kirillov, Alexander and Mintun, Eric and Ravi, Nikhila and Mao, Hanzi and Rolland, Chloe and Gustafson, Laura and Xiao, Tete and Whitehead, Spencer and Berg, Alexander C and Lo, Wan-Yen and others},
  booktitle={Proceedings of the IEEE/CVF international conference on computer vision},
  pages={4015--4026},
  year={2023}
}

@misc{google2025gemini3flash,
  title        = {Gemini 3 Flash: Frontier Intelligence Built for Speed},
  author       = {{Google}},
  year         = {2025},
  howpublished = {\url{https://blog.google/products-and-platforms/products/gemini/gemini-3-flash}},
  note         = {Google Blog. Accessed: 2026-06-18}
}

@inproceedings{fu2025video,
  title={Video-mme: The first-ever comprehensive evaluation benchmark of multi-modal llms in video analysis},
  author={Fu, Chaoyou and Dai, Yuhan and Luo, Yongdong and Li, Lei and Ren, Shuhuai and Zhang, Renrui and Wang, Zihan and Zhou, Chenyu and Shen, Yunhang and Zhang, Mengdan and others},
  booktitle={Proceedings of the IEEE/CVF conference on computer vision and pattern recognition},
  pages={24108--24118},
  year={2025}
}

@inproceedings{li2024seed,
  title={Seed-bench: Benchmarking multimodal large language models},
  author={Li, Bohao and Ge, Yuying and Ge, Yixiao and Wang, Guangzhi and Wang, Rui and Zhang, Ruimao and Shan, Ying},
  booktitle={Proceedings of the IEEE/CVF Conference on Computer Vision and Pattern Recognition},
  pages={13299--13308},
  year={2024}
}

@inproceedings{yue2024mmmu,
  title={Mmmu: A massive multi-discipline multimodal understanding and reasoning benchmark for expert agi},
  author={Yue, Xiang and Ni, Yuansheng and Zhang, Kai and Zheng, Tianyu and Liu, Ruoqi and Zhang, Ge and Stevens, Samuel and Jiang, Dongfu and Ren, Weiming and Sun, Yuxuan and others},
  booktitle={Proceedings of the IEEE/CVF conference on computer vision and pattern recognition},
  pages={9556--9567},
  year={2024}
}

@article{ma2024mmlongbench,
  title={Mmlongbench-doc: Benchmarking long-context document understanding with visualizations},
  author={Ma, Yubo and Zang, Yuhang and Chen, Liangyu and Chen, Meiqi and Jiao, Yizhu and Li, Xinze and Lu, Xinyuan and Liu, Ziyu and Ma, Yan and Dong, Xiaoyi and others},
  journal={Advances in Neural Information Processing Systems},
  volume={37},
  pages={95963--96010},
  year={2024}
}

@inproceedings{
meng2025mmiu,
title={{MMIU}: Multimodal Multi-image Understanding for Evaluating Large Vision-Language Models},
author={Fanqing Meng and Jin Wang and Chuanhao Li and Quanfeng Lu and Hao Tian and Tianshuo Yang and Jiaqi Liao and Xizhou Zhu and Jifeng Dai and Yu Qiao and Ping Luo and Kaipeng Zhang and Wenqi Shao},
booktitle={The Thirteenth International Conference on Learning Representations},
year={2025},
url={https://openreview.net/forum?id=WsgEWL8i0K}
}

@inproceedings{liu2024mmbench,
  title={Mmbench: Is your multi-modal model an all-around player?},
  author={Liu, Yuan and Duan, Haodong and Zhang, Yuanhan and Li, Bo and Zhang, Songyang and Zhao, Wangbo and Yuan, Yike and Wang, Jiaqi and He, Conghui and Liu, Ziwei and others},
  booktitle={European conference on computer vision},
  pages={216--233},
  year={2024},
  organization={Springer}
}

@inproceedings{
dingjie2024milebench,
title={MileBench: Benchmarking {MLLM}s in Long Context},
author={Song Dingjie and Shunian Chen and Guiming Hardy Chen and Fei Yu and Xiang Wan and Benyou Wang},
booktitle={First Conference on Language Modeling},
year={2024},
url={https://openreview.net/forum?id=Uhwze2LEwq}
}

@article{tang2025lego,
  title={Lego-puzzles: How good are mllms at multi-step spatial reasoning?},
  author={Tang, Kexian and Gao, Junyao and Zeng, Yanhong and Duan, Haodong and Sun, Yanan and Xing, Zhening and Liu, Wenran and Lyu, Kaifeng and Chen, Kai},
  journal={arXiv preprint arXiv:2503.19990},
  year={2025}
}

@inproceedings{dang2025ecbench,
  title={Ecbench: Can multi-modal foundation models understand the egocentric world? a holistic embodied cognition benchmark},
  author={Dang, Ronghao and Yuan, Yuqian and Zhang, Wenqi and Xin, Yifei and Zhang, Boqiang and Li, Long and Wang, Liuyi and Zeng, Qinyang and Li, Xin and Bing, Lidong},
  booktitle={Proceedings of the IEEE/CVF Conference on Computer Vision and Pattern Recognition},
  pages={24593--24602},
  year={2025}
}

@inproceedings{lu2024mathvista,
  title={Mathvista: Evaluating mathematical reasoning of foundation models in visual contexts},
  author={Lu, Pan and Bansal, Hritik and Xia, Tony and Liu, Jiacheng and Li, Chunyuan and Hajishirzi, Hannaneh and Cheng, Hao and Chang, Kai-Wei and Galley, Michel and Gao, Jianfeng},
  booktitle={International Conference on Learning Representations},
  volume={2024},
  pages={23439--23554},
  year={2024}
}

@inproceedings{li2024mvbench,
  title={Mvbench: A comprehensive multi-modal video understanding benchmark},
  author={Li, Kunchang and Wang, Yali and He, Yinan and Li, Yizhuo and Wang, Yi and Liu, Yi and Wang, Zun and Xu, Jilan and Chen, Guo and Luo, Ping and others},
  booktitle={Proceedings of the IEEE/CVF Conference on Computer Vision and Pattern Recognition},
  pages={22195--22206},
  year={2024}
}

@inproceedings{wang2025muirbench,
  title={Muirbench: A comprehensive benchmark for robust multi-image understanding},
  author={Wang, Fei and Fu, Xingyu and Huang, James Y and Li, Zekun and Liu, Qin and Liu, Xiaogeng and Ma, Mingyu Derek and Xu, Nan and Zhou, Wenxuan and Zhang, Kai and others},
  booktitle={International Conference on Learning Representations},
  volume={2025},
  pages={62624--62650},
  year={2025}
}

@InProceedings{Lyu_2026_CVPR,
    author    = {Lyu, Wenbo and Du, Yingjun and Zhao, Jinglin and Zhen, Xiantong and Shao, Ling},
    title     = {VisChainBench: Benchmarking Multi-Image, Multi-Turn Visual Reasoning Beyond Language Priors for Real-World AI Challenges},
    booktitle = {Proceedings of the IEEE/CVF Conference on Computer Vision and Pattern Recognition (CVPR) Workshops},
    month     = {June},
    year      = {2026},
    pages     = {9223-9232}
}

@inproceedings{wang2024mementos,
  title={Mementos: A comprehensive benchmark for multimodal large language model reasoning over image sequences},
  author={Wang, Xiyao and Zhou, Yuhang and Liu, Xiaoyu and Lu, Hongjin and Xu, Yuancheng and He, Feihong and Yoon, Jaehong and Lu, Taixi and Liu, Fuxiao and Bertasius, Gedas and others},
  booktitle={Proceedings of the 62nd Annual Meeting of the Association for Computational Linguistics (Volume 1: Long Papers)},
  pages={416--442},
  year={2024}
}

\clearpage
\appendix
\section{Task Taxonomy Details}
\label{app:task_details}
Tables~\ref{tab:task_taxonomy_a} and~\ref{tab:task_taxonomy_b} present the complete 14-task taxonomy with all 73 fine-grained sub-task codes. Each code specifies the exact reasoning skill probed, enabling per-skill diagnostic evaluation.
\begin{table*}[p]
\centering
\caption{Complete task taxonomy and sub-task code catalog for M$^3$-Bench (Part 1 of 2). 
Tasks are organized by dimension (Dim.) and cognitive level (Lvl.), and further decomposed into fine-grained sub-task. Codes ending in \texttt{-OTHER} denote open-set categories for domain-specific variations.}
\label{tab:task_taxonomy_a}
\footnotesize
\setlength{\tabcolsep}{4pt}
\renewcommand{\arraystretch}{1.25}
\begin{tabularx}{\textwidth}{l l l >{\raggedright\arraybackslash}X}
\toprule
\textbf{Task} & \textbf{Dim./Lvl.} & \textbf{Code} & \textbf{Description} \\
\midrule
  &  & TR-1 & Read a visible 6-digit part ordering code from the manual. \\
\rowcolor{rowgray}
  & & TR-2 & Read a printed document identifier or code string. \\
  & & TR-3 & Recognize quantity annotations associated with parts or tools. \\
\rowcolor{rowgray}
  & & TR-4 & Identify visible page numbers or assembly step numbers. \\
  & & TR-5 & Map a part label to its corresponding code or quantity. \\
\rowcolor{rowgray}
  & & TR-6 & Read visible measurement values or tool specifications. \\
  & & AR-1 & Recognize the material category of a visible component. \\
\rowcolor{rowgray}
  & & AR-2 & Identify fine-grained surface or shape features of a component. \\
\multirow{-9}{*}{Text/Attribute Recognition}
  & \multirow{-9}{*}{Semantic / L1}
  & AR-3 & Determine the visible assembly state of a component. \\
\midrule
  &  & SI-1 & Interpret prohibition symbols indicating forbidden actions. \\
\rowcolor{rowgray}
  & & SI-2 & Interpret warning or attention symbols in assembly instructions. \\
  & & SI-3 & Understand zoom-in or detail-callout symbols. \\
\rowcolor{rowgray}
  & & SI-4 & Interpret rotation, flipping, or orientation cues. \\
  & & SI-5 & Interpret symbols requiring cooperation or two-person handling. \\
\rowcolor{rowgray}
  & & SI-6 & Interpret waiting-time or duration-related symbols. \\
  & & SI-7 & Identify tool requirement symbols in the instruction page. \\
\rowcolor{rowgray}
  & & SI-8 & Distinguish correct and incorrect assembly examples. \\
\multirow{-9}{*}{Symbol Interpretation}
  & \multirow{-9}{*}{Semantic / L1}
  & SI-OTHER & Interpret other domain-specific instructional symbols. \\
\midrule
\rowcolor{rowgray}
Visual Grounding & Semantic / L1 & — & Localize a described component by selecting the correct visual region. \\
\midrule
  &  & SR-1 & Determine whether a component is placed inside or outside another part. \\
\rowcolor{rowgray}
  & & SR-2 & Determine whether a component faces the front or back side. \\
  & & SR-3 & Determine vertical relations such as top, bottom, above, or below. \\
\rowcolor{rowgray}
  & & SR-4 & Distinguish whether a part passes through or inserts into a hole. \\
  & & SR-5 & Identify the target hole, slot, or alignment position. \\
\rowcolor{rowgray}
  & & SR-6 & Determine whether two components are parallel or perpendicular. \\
  & & SR-7 & Determine left-right relations under a clear visual reference. \\
\rowcolor{rowgray}
\multirow{-8}{*}{Spatial Relation Reasoning}
  & \multirow{-8}{*}{Spatial / L1}
  & SR-OTHER & Reason about other local spatial relations between components. \\
\midrule
  &  & PO-1 & Infer orientation from asymmetric hole patterns. \\
\rowcolor{rowgray}
  & & PO-2 & Infer orientation from grooves, slots, or rail structures. \\
  & & PO-3 & Infer orientation from notches, chamfers, or cut-out shapes. \\
\rowcolor{rowgray}
  & & PO-4 & Distinguish front-facing and back-facing sides of a component. \\
  & & PO-5 & Determine orientation based on explicit arrow cues. \\
\rowcolor{rowgray}
\multirow{-6}{*}{Pose \& Orientation Understanding}
  & \multirow{-6}{*}{Spatial / L1}
  & PO-OTHER & Infer orientation from other visible structural cues. \\
\bottomrule
\end{tabularx}
\end{table*}

\begin{table*}[p]
\centering
\caption{Complete task taxonomy and sub-task code catalog for M$^3$-Bench (Part 2 of 2, continued).}
\label{tab:task_taxonomy_b}
\footnotesize
\setlength{\tabcolsep}{4pt}
\renewcommand{\arraystretch}{1.25}
\begin{tabularx}{\textwidth}{l l l >{\raggedright\arraybackslash}X}
\toprule
\textbf{Task} & \textbf{Dim./Lvl.} & \textbf{Code} & \textbf{Description} \\
\midrule
  &  & CVSR-1 & Match the same component across different viewpoints. \\
\rowcolor{rowgray}
  & & CVSR-2 & Reason about correspondence after flipping or rotation. \\
  & & CVSR-3 & Match a zoomed-in detail to its location in the full view. \\
\rowcolor{rowgray}
  & & CVSR-4 & Re-identify a partially occluded component across views. \\
  & & CVSR-5 & Predict the result of a rotation or flipping operation. \\
\rowcolor{rowgray}
  & & CVSR-6 & Identify the type of spatial transformation between views. \\
  & & CVSR-7 & Determine the axis or direction of a spatial transformation. \\
\rowcolor{rowgray}
  & & CVSR-8 & Locate a specific feature after spatial transformation. \\
\multirow{-9}{*}{Cross-view Spatial Reasoning}
  & \multirow{-9}{*}{Spatial / L2}
  & CVSR-OTHER & Perform other cross-view spatial reasoning operations. \\
\midrule
\rowcolor{rowgray}
  &  & AC-1 & Recognize insertion actions involving pins, screws, rods, or holes. \\
  & & AC-2 & Recognize tightening or loosening actions. \\
\rowcolor{rowgray}
  & & AC-3 & Recognize tapping or hammering actions. \\
  & & AC-4 & Recognize pressing or snap-fit assembly actions. \\
\rowcolor{rowgray}
  & & AC-5 & Recognize alignment actions before fastening or insertion. \\
  & & AC-6 & Recognize sliding actions along rails or tracks. \\
\rowcolor{rowgray}
  & & AC-7 & Recognize rotation or flipping actions within a step. \\
  & & AC-8 & Recognize holding or supporting actions during assembly. \\
\rowcolor{rowgray}
\multirow{-9}{*}{Action Understanding}
  & \multirow{-9}{*}{Temporal / L1}
  & AC-OTHER & Recognize other visible assembly actions. \\
\midrule
  &  & DS-1 & Identify newly added components between two assembly states. \\
\rowcolor{rowgray}
  & & DS-2 & Detect visible state changes of an existing component. \\
  & & DS-3 & Identify components that are removed or repositioned. \\
\rowcolor{rowgray}
  & & DS-4 & Detect changes in the number of visible components. \\
  & & DS-5 & Detect structural changes in the assembled object. \\
\rowcolor{rowgray}
\multirow{-6}{*}{Multi-image Difference Spotting}
  & \multirow{-6}{*}{Temporal / L2}
  & DS-OTHER & Identify other meaningful visual differences across images. \\
\midrule
  &  & SI-1 & Infer the missing action connecting two assembly states. \\
\rowcolor{rowgray}
  & & SI-2 & Infer the missing component added between two states. \\
  & & SI-3 & Infer the tool, technique, or operation used in the missing step. \\
\rowcolor{rowgray}
  & & SI-4 & Verify the correct action order between two states. \\
\multirow{-5}{*}{Action/Step Interpolation}
  & \multirow{-5}{*}{Temporal / L2}
  & SI-OTHER & Infer other missing intermediate procedural information. \\
\midrule
\rowcolor{rowgray}
  &  & FR-1 & Count the cumulative use of a part across multiple steps. \\
  & & FR-2 & Identify the first or last occurrence of a specific part. \\
\rowcolor{rowgray}
  & & FR-3 & Track how a sub-assembly evolves across steps. \\
  & & FR-4 & Compare part usage or quantities across different steps. \\
\rowcolor{rowgray}
  & & FR-5 & Verify consistency between parts lists and assembly steps. \\
  & & FR-6 & Retrieve recurring details such as orientation, position, or color across steps. \\
\rowcolor{rowgray}
\multirow{-7}{*}{Long-context Fact Retrieval}
  & \multirow{-7}{*}{Temporal / L3}
  & FR-OTHER & Retrieve other long-range procedural facts across images. \\
\midrule
Temporal Ordering & Temporal / L3 & — & Arrange shuffled step images into the correct procedural order. \\
\rowcolor{rowgray}
Step Prediction & Temporal / L3 & — & Predict the next assembly step from preceding steps. \\
Goal Inference & Temporal / L3 & — & Infer the final product from partial assembly evidence. \\
\rowcolor{rowgray}
Procedural Anomaly Detection & Temporal / L3 & — & Identify the anomalous or out-of-place step in a sequence. \\
\bottomrule
\end{tabularx}
\end{table*}

\section{Dataset Examples}
\label{app:examples}
\begin{figure*}[!ht]
    \centering
    \includegraphics[width=\textwidth]{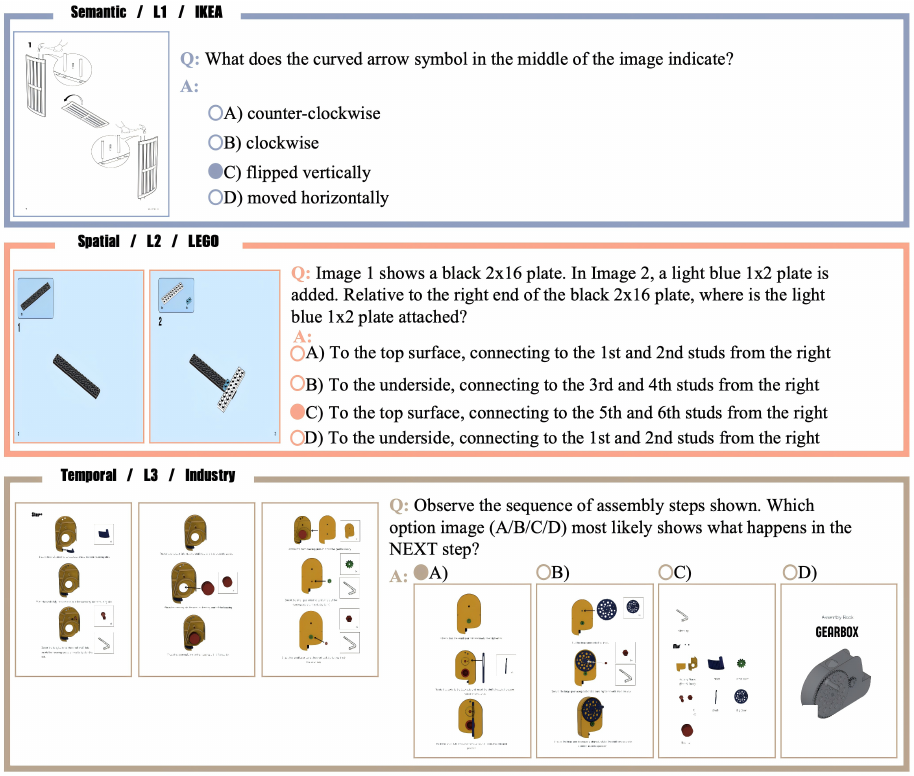}
    \caption{Representative examples from M$^3$-Bench, each spanning a different dimension, cognitive level, and data domain. Correct answers are indicated by filled circles.}
    \label{fig:task_examples}
\end{figure*}

Figure~\ref{fig:task_examples} shows representative examples from M$^3$-Bench, illustrating how cognitive dimension, level, and domain jointly shape question complexity—from single-image symbol recognition (Semantic/L1) to cross-image spatial reasoning (Spatial/L2) and multi-step prediction (Temporal/L3).

\section{Construction Details}
\label{app:pipeline}

\subsection{Main QA Construction}

We apply a multi-stage quality control pipeline where each stage operates on the output of its predecessor. Items failing any criterion are flagged for downstream repair or human review rather than directly discarded.

\paragraph{Stage 0: Format Validation.}
Each generated JSON is checked for required fields (\texttt{question}, \texttt{options}, \texttt{answer}, \texttt{category}) and structural constraints (exactly 4 options for MC, valid answer label).

\paragraph{Stage 1: Rule-Based Filtering.}
Items are removed or flagged based on four sub-filters applied sequentially:
(a)~exact deduplication by normalized (question, answer, PDF) tuples;
(b)~fuzzy deduplication within the same (task, PDF) group using Levenshtein similarity $\geq$85\%;
(c)~option quality filtering, removing items containing ``none/all of the above'' patterns and flagging options with length coefficient of variation $>$2.0;
(d)~information leakage detection, flagging items where the answer text appears verbatim in the question ($>$3 characters).

\paragraph{Stage 2: Textual Bias Detection.}
A text-only LLM receives each question and its options \emph{without} any images. If the model answers correctly, the item is classified by confidence level: \emph{high} ($\geq$0.8), \emph{medium} ($\geq$0.5), or \emph{low} ($<$0.5). High- and medium-bias items are flagged for subsequent repair (Stage~3) rather than discarded directly.

\paragraph{Stage 3: LLM-Based Repair.}
Flagged items are classified as either \emph{knowledge leakage} (question/options contain over-descriptive visual language matching predefined patterns) or \emph{weak distractors} (correct with confidence $\geq$0.5 but no leakage pattern). Leaked items undergo full question-and-option rewriting; weak-distractor items have only incorrect options regenerated. Repaired items are re-tested with Stage~2; those still biased or failing structural validation are flagged for human review.

\paragraph{Stage 4: Multi-Model VLM Cross-Verification.}
Each QA pair is independently answered by four VLMs. An item passes if \emph{at least one} verifier agrees with the annotated ground-truth answer; items where \emph{all four} verifiers disagree are flagged for human review.

\paragraph{Stage 5: Human Verification.}
A 20\% stratified random subset (balanced across dimensions, levels, and domains) is reviewed by human annotators, together with all items flagged in Stages~1--4. Annotators verify question clarity, answer correctness, and image relevance; identified errors are corrected in place.
\subsection{Unanswerable QA Construction}
\label{app:ua_details}

We construct 5,081 unanswerable instances using five perturbations. Table~\ref{tab:ua_strategies} shows the quota and mechanism for each perturbation.

\begin{table}[h]
\centering
\footnotesize
\setlength{\tabcolsep}{3pt}
\begin{tabular}{@{}l c p{4.5cm}@{}}
\toprule
\textbf{Perturbation} & \textbf{Quota} & \textbf{Mechanism} \\
\midrule
Image Swap & 1,440 & Replace original images with ones from a different manual in the same domain. \\
\addlinespace
Entity Modify & 1,200 & LLM modifies one entity to reference something absent from images; VLM verifies. \\
\addlinespace
All-Wrong Options & 960 & Replace correct option with a plausible distractor, making all options wrong. \\
\addlinespace
Image Shuffle & 720 & Permute input image order, breaking temporal/spatial dependencies. \\
\addlinespace
Cross-Domain & 480 & Inject an image from a different domain (IKEA/LEGO/Industrial cross-swap). \\
\bottomrule
\end{tabular}
\caption{Five perturbations for unanswerable question construction.}
\label{tab:ua_strategies}
\end{table}

For all MC-format unanswerable questions, an additional option is appended:
\begin{quote}
\emph{``E.\ This question cannot be answered based on the given images.''}
\end{quote}

\noindent\textbf{Applicability.} Image Swap and Cross-Domain Injection are applicable to all task types. Entity Modification perturbation questions with concrete entity references. All-Wrong Options applies to MC questions only. Image Shuffle is restricted to multi-image questions ($\geq$2 images) with ordering dependencies.

\noindent\textbf{Verification.} For Entity Modification, a VLM verifier independently checks that the modified question is indeed unanswerable given the original images. Items failing verification are re-generated or discarded.

\subsection{Multi-Turn QA Construction}
\label{app:mt_details}
We construct 722 multi-turn sessions (5,234 total turns) in two paradigms:
\paragraph{Independent Multi-Turn (451 sessions, 3,608 turns).}
Each session contains 8 turns covering diverse cognitive dimensions on shared image context. The turns follow a fixed template progressing through dimensions and levels (Table~\ref{tab:mt_independent}).

\begin{table}[h]
\centering
\footnotesize
\begin{tabular}{@{}c l l l@{}}
\toprule
\textbf{Turn} & \textbf{Dimension} & \textbf{Level} & \textbf{Role} \\
\midrule
1 & Semantic  & L1 & Text / symbol recognition \\
2 & Semantic  & L1 & Text / symbol recognition \\
3 & Spatial   & L1 & Relations / orientation \\
4 & Spatial   & L2 & Cross-view comparison \\
5 & Temporal  & L1 & Action understanding \\
6 & Temporal  & L2 & Step interpolation \\
7 & Reasoning & L3 & Retrieval / goal inference \\
8 & Reasoning & L3 & Retrieval / goal inference \\
\bottomrule
\end{tabular}
\caption{Turn template for Independent multi-turn sessions.}
\label{tab:mt_independent}
\end{table}

All 8 turns are independently answerable with no inter-turn dependency. Each turn is sampled from the main dataset matching the specified dimension and level; any turn sourced from an MC-format question is automatically rewritten into open-ended format by an LLM.

\paragraph{Chained Multi-Turn (271 sessions, 1,626 turns).}
Each session contains 6 turns with explicit dependency chains (Table~\ref{tab:mt_chained}), where later questions build upon information established in earlier turns:

\begin{table}[h]
\centering
\footnotesize
\begin{tabular}{@{}c l l l@{}}
\toprule
\textbf{Turn} & \textbf{Level} & \textbf{Stage} & \textbf{Depends On} \\
\midrule
1 & L1 & Basic perception & --- \\
2 & L1 & Spatial locating & Turn 1 \\
3 & L2 & Cross-image comparison & Turn 2 \\
4 & L2 & Spatial relations & Turn 3 \\
5 & L3 & Step reasoning & Turns 3, 4 \\
6 & L3 & Comprehensive judgment & Turns 4, 5 \\
\bottomrule
\end{tabular}
\caption{Turn template for Chained multi-turn sessions.}
\label{tab:mt_chained}
\end{table}

Turn~1 is sampled from the main dataset (MC questions are rewritten to open-ended format). Turns~2--6 are generated by a VLM that receives the assembly images along with the full conversation history and a target cognitive stage specification. The VLM generates questions that logically build upon previous answers, creating natural reasoning chains.
\subsection{Prompt Templates}
\label{app:prompts}

We present four representative prompt templates covering each major stage of the M$^3$-Bench construction pipeline. All prompts are shown verbatim as deployed; placeholder variables are denoted with curly braces (e.g., \texttt{\{question\}}, \texttt{\{field\}}).

\subsubsection*{QA Generation Prompts}

\begin{tcolorbox}[
  breakable,
  colframe=teal!80!black,
  colback=teal!5!white,
  title={\textbf{L1 --- Semantic: Text \& Attribute Recognition}
         \hfill\normalfont\small Single image $\cdot$ Gemini-3-Flash},
  fonttitle=\bfseries\small,
  before upper={\ttfamily\footnotesize\setlength{\parindent}{0pt}\raggedright}
]
You are an expert in evaluating multimodal large language models.
You will be given a single page image from an IKEA instruction manual.\\[5pt]
\textbf{[Task Objective]}\\
Generate ONE high-quality multiple-choice question that tests either:\\
(A) Text Recognition: recognizing text/numbers printed in the manual image; OR\\
(B) Instance Attribute Recognition: recognizing fine-grained, visually grounded
    attributes of parts.\\[5pt]
\textbf{[Question Type Catalog --- choose exactly ONE type]}\\
TR-1 (Part ordering code): Ask for a 6-digit part ordering code shown in the parts list.\\
TR-2 (Document/code string): Ask for a printed code string such as
      "AA-xxxxxx-x".\\
TR-3 (Quantity text): Ask about quantities such as "1x",
      "2x", "x4" next to a part.\\
TR-4 (Page/step number): Ask for the page number or a step number if clearly printed.\\
...\\[5pt]
\textbf{[Answer \& Distractor Rules]}\\
1.\ The correct answer must be EXACT and unambiguous.\\
2.\ Options must be 4 items total (A/B/C/D). Exactly ONE correct.\\
3.\ Distractors: for numeric/text types, use other numbers from the same page
    or near-miss variants.\\[5pt]
\textbf{[Failure Handling]}\\
If you cannot find evidence with high confidence, return skip=true.\\[5pt]
\textbf{[Output JSON]}\\
\{"skip": false, "reason": "...", "question": "...",
"options": ["A","B","C","D"], "answer": "..."\}
\end{tcolorbox}

\subsubsection*{Quality Control Prompts}

\begin{tcolorbox}[
  breakable,
  colframe=orange!60!black,
  colback=orange!3!white,
  title={\textbf{Stage 4 --- VLM Cross-Verification}
         \hfill\normalfont\small independent VLM judge},
  fonttitle=\bfseries\small,
  before upper={\ttfamily\footnotesize\setlength{\parindent}{0pt}\raggedright}
]
\textbf{[System Prompt]}\\[3pt]
You are an expert visual question answering evaluator.\\
You will be given one or more images and a multiple-choice question
with four options (A/B/C/D).\\
Carefully examine ALL provided images and select the single best answer.\\[3pt]
Respond with ONLY a JSON object in this exact format:\\
\{"answer": "\textless{}A|B|C|D\textgreater{}"\}\\[10pt]
\textbf{[User Message Template]}\\[3pt]
Question:\\
\{question\}\\[3pt]
Options:\\
A:\ \{option\_a\}\\
B:\ \{option\_b\}\\
C:\ \{option\_c\}\\
D:\ \{option\_d\}
\end{tcolorbox}

\subsubsection*{Unanswerable Question Prompts}

\begin{tcolorbox}[
  breakable,
  colframe=red!70!black,
  colback=red!5!white,
  title={\textbf{Unanswerable --- Entity Modification}
         \hfill\normalfont\small LLM-based perturbation},
  fonttitle=\bfseries\small,
  before upper={\ttfamily\footnotesize\setlength{\parindent}{0pt}\raggedright}
]
\textbf{[System Prompt]}\\[3pt]
You are a dataset construction assistant for assembly instruction manual VQA benchmarks.\\[3pt]
Your task: Given a multiple-choice question about assembly instruction images, modify ONE key entity in the question so that it becomes UNANSWERABLE based on the given images. The modified question must be grammatically correct and natural-sounding.\\[5pt]
\textbf{Rules:}\\
1.\ Change exactly ONE entity (part name, color, step number, symbol, material, spatial reference, etc.)\\
2.\ The replacement entity must be something that does NOT exist in the referenced images.\\
3.\ The replacement must be the SAME type as the original (e.g., color$\to$color, tool$\to$tool).\\
4.\ The modified question must remain grammatically correct and natural.\\
5.\ Do NOT change the question structure or add/remove clauses.\\
6.\ Choose replacements that are clearly impossible in assembly manuals (e.g., ``magenta'' instead of ``red'', ``titanium'' instead of ``wood'').\\[5pt]
\textbf{[Output JSON]}\\
\{"original\_entity": "...", "replacement\_entity": "...",\\
\phantom{\{}"entity\_type": "color|symbol|fastener|...",\\
\phantom{\{}"modified\_question": "...", "reason": "..."\}\\[10pt]
\textbf{[User Message Template]}\\[3pt]
Below is a question about assembly instruction images. Modify one key entity to make it unanswerable.\\[3pt]
Question: \{question\}\\
Options: A: \{option\_a\}\ \ B: \{option\_b\}\ \ C: \{option\_c\}\ \ D: \{option\_d\}\\
Correct answer: \{answer\_label\}\\
Field: \{field\}\ \ Task type: \{task\}\ \ Dimension: \{dimension\}
\end{tcolorbox}

\subsubsection*{Multi-Turn Session Prompts}

\begin{tcolorbox}[
  breakable,
  colframe=purple!50!black,
  colback=purple!3!white,
  title={\textbf{Multi-Turn --- Chained Turn Generation (Turns 2--6)}
         \hfill\normalfont\small VLM with conversation history},
  fonttitle=\bfseries\small,
  before upper={\ttfamily\footnotesize\setlength{\parindent}{0pt}\raggedright}
]
\textbf{[System Prompt]}\\[3pt]
You are a multi-turn VQA dialogue generator for assembly instruction manuals.\\[3pt]
Your task: Given assembly instruction images and the conversation history so far, generate the NEXT turn's question and reference answer. The new question must logically build on previous turns.\\[5pt]
\textbf{Cognitive stages and levels:}\\
--- L1\_Perception: Basic visual recognition (parts, symbols, spatial positions)\\
--- L2\_Comparison: Cross-image or cross-step comparison, change detection\\
--- L3\_Reasoning: Multi-step reasoning, causal inference, global judgment\\[5pt]
\textbf{Rules:}\\
1.\ The new question MUST reference or build upon information from the specified dependent turns.\\
2.\ The question should match the target cognitive level and stage.\\
3.\ Provide a concise reference answer (1--3 sentences).\\
4.\ Keep the same language as the conversation history.\\
5.\ The question must be answerable from the given assembly instruction images.\\
6.\ Do NOT repeat questions from previous turns.\\
7.\ Make the dependency natural---do not force artificial connections.\\[5pt]
\textbf{[Output JSON]}\\
\{"question": "...", "answer\_text": "...",\\
\phantom{\{}"task": "short task label", "dimension": "Semantic|Spatial|Temporal"\}\\[10pt]
\textbf{[User Message Template]}\\[3pt]
Continue the multi-turn conversation about these assembly instruction images.\\[3pt]
Conversation history:\\
\{conversation\_history\}\\[3pt]
Target for the next turn:\\
--- Turn number: \{turn\_id\}\\
--- Target cognitive level: \{target\_level\}\\
--- Target stage: \{target\_stage\}\\
--- Must build upon turn(s): \{depends\_on\_turns\}\\[3pt]
Generate the next question and reference answer.
\end{tcolorbox}

\section{Dataset Statistics}
\label{app:ds}

\subsection{Raw Data Collection Details}
\label{app:raw_data}
\begin{figure}[!htbp]
    \centering
    \includegraphics[width=\columnwidth]{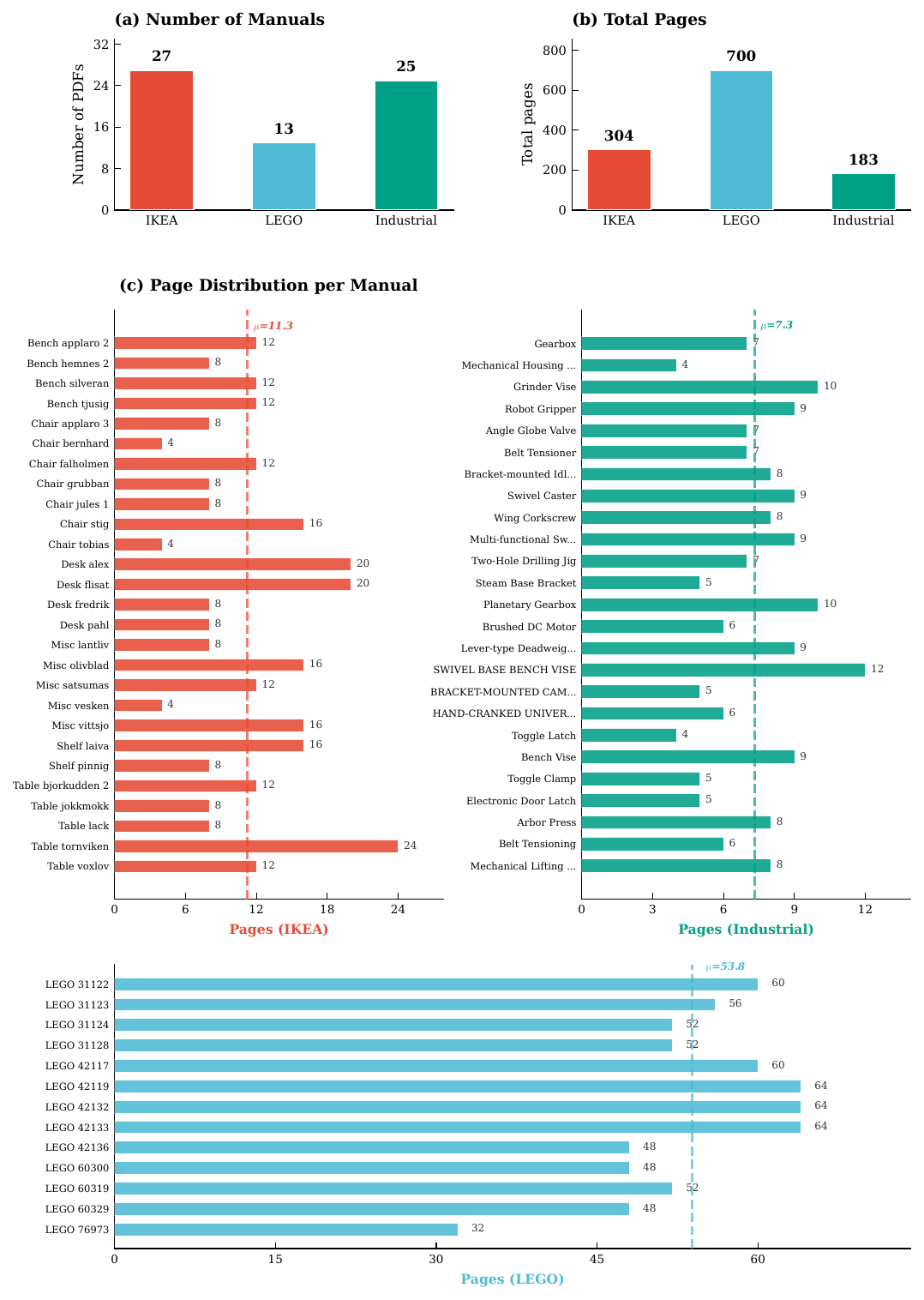}
    \caption{Statistics of the raw PDF manual collection across three domains: IKEA, LEGO, and Industrial.}
    \label{fig:raw_data_stats}
\end{figure}

Figure~\ref{fig:raw_data_stats} summarizes the page count and product category distribution of the 65 source manuals across three domains.
\subsection{Main Dataset Details}
\label{app:main_data}
\begin{figure}[!htbp]
    \centering
    \includegraphics[width=\columnwidth]{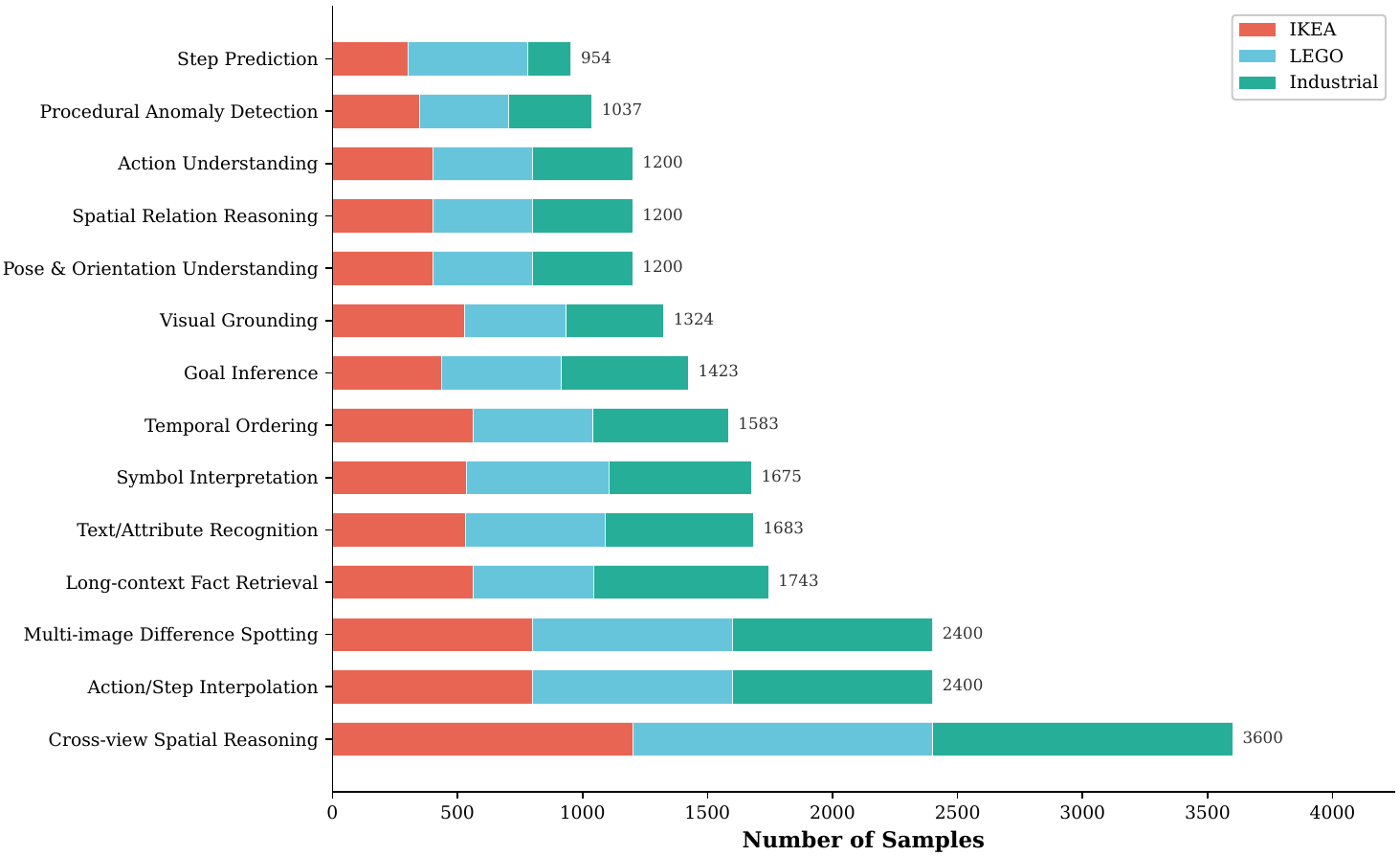}
    \caption{Sample distribution across task types.}
    \label{fig:task_distribution}
\end{figure}

Figure~\ref{fig:task_distribution} shows the sample count for each of the 14 task types, broken down by domain.

\section{Evaluation Details}
\label{app:eval_details}

\subsection{Model Details}
\label{app:model_details}

We evaluate 33 MLLMs in total: 15 closed-source models accessed via API (Table~\ref{tab:model_details_closed}) and 18 open-source models deployed locally (Table~\ref{tab:model_details_open}).

\begin{table}[h]
\centering
\footnotesize
\setlength{\tabcolsep}{4pt}
\begin{tabular}{@{}l l c@{}}
\toprule
\textbf{Model} & \textbf{Provider} & \textbf{Thinking} \\
\midrule
GPT-5 & OpenAI & \xmark \\
GPT-5.4-nano & OpenAI & \xmark \\
GPT-4o & OpenAI & \xmark \\
GPT-4o-mini & OpenAI & \xmark \\
Gemini-2.5-Pro-Thinking & Google & \cmark \\
Gemini-2.5-Pro & Google & \xmark \\
Gemini-2.5-Flash & Google & \xmark \\
Gemini-2.5-Flash-Thinking & Google & \cmark \\
Gemini-2.0-Flash & Google & \xmark \\
Gemini-1.5-Pro & Google & \xmark \\
Seed-1.8 & ByteDance & \xmark \\
Doubao-Seed-2.0-Lite & ByteDance & \cmark \\
Kimi-K2.5 & Moonshot AI & \xmark \\
Qwen2.5-VL-72B & Alibaba & \xmark \\
Qwen3-VL-235B & Alibaba & \xmark \\
\bottomrule
\end{tabular}
\caption{Closed-source models evaluated in M$^3$-Bench.}
\label{tab:model_details_closed}
\end{table}

\begin{table}[h]
\centering
\footnotesize
\setlength{\tabcolsep}{4pt}
\begin{tabular}{@{}l c c c@{}}
\toprule
\textbf{Model} & \textbf{Params} & \textbf{Multi-Img} & \textbf{Precision} \\
\midrule
InternVL2.5-8B & 8B & Native & bf16 \\
InternVL2.5-4B & 4B & Native & bf16 \\
InternVL3-8B & 8B & Native & bf16 \\
InternVL3-2B & 2B & Native & bf16 \\
Qwen2.5-VL-7B & 7B & Native & bf16 \\
Qwen2.5-VL-3B & 3B & Native & bf16 \\
LLaVA-OneVision-7B & 7B & Native & fp16 \\
LLaVA-NeXT-Interleave-7B & 7B & Native & fp16 \\
LLaVA-1.6-Vicuna-7B & 7B & Grid & fp16 \\
IDEFICS2-8B & 8B & Native & bf16 \\
IDEFICS3-8B-LLaMA3 & 8B & Native & bf16 \\
Mantis-8B & 8B & Native & bf16 \\
MiniCPM-V-2.6 & 8B & Native & bf16 \\
Phi-4-Multimodal & 5.6B & Native & bf16 \\
Phi-3.5-Vision & 4.2B & Native & bf16 \\
mPLUG-Owl3-7B & 7B & Native & bf16 \\
LLaMA-3.2-11B-Vision & 11B & Grid & bf16 \\
SmolVLM2-2.2B & 2.2B & Native & bf16 \\
\bottomrule
\end{tabular}
\caption{Open-source models evaluated in M$^3$-Bench. \textbf{Multi-Img}: Native = accepts multiple images separately; Grid = images concatenated into a numbered grid.}
\label{tab:model_details_open}
\end{table}

\subsection{Inference Configuration}
\label{app:infer_config}

\paragraph{Closed-source models.}
All closed-source models are accessed via their respective APIs with temperature$=$0 and top\_p$=$1. For requests exceeding a model's per-call image limit, images are concatenated into a numbered grid (cell size 448$\times$448 pixels).

\paragraph{Open-source models.}
All open-source models are deployed on NVIDIA A100 80GB GPUs using HuggingFace Transformers. We use greedy decoding (temperature$=$0, do\_sample$=$False) with max\_new\_tokens$=$128. For single-image models (Grid in Table~\ref{tab:model_details_open}) and for any model whose native image limit is exceeded, multiple images are concatenated into a numbered grid with the same cell size.

\subsection{Evaluation Protocol}
\label{app:eval_protocol}

\paragraph{Multiple-choice.}
We extract the predicted option letter from the model's response using rule-based pattern matching. If extraction fails, the response is marked as incorrect. Each question is tested under four cyclic option rotations (ABCD $\to$ BCDA $\to$ CDAB $\to$ DABC). A question is scored as correct under \textbf{Strict} only if all 4 passes yield the ground-truth answer after mapping back to original positions.

\paragraph{Open-ended.}
GPT-5.4-nano serves as a judge, assigning each response a score of 1.0 (correct), 0.5 (partially correct), or 0.0 (incorrect) based on semantic alignment with the ground-truth answer. The judge prompt is shown below.

\begin{tcolorbox}[colback=blue!3!white, colframe=blue!50!black, title=Open-ended Judge Prompt, fonttitle=\bfseries\small, fontupper=\footnotesize, breakable]
You are an evaluation judge. Given a question, a ground-truth answer, and a model's response, rate the response as:
\begin{itemize}[leftmargin=*,itemsep=1pt]
    \item ``correct'' if it is semantically equivalent to the ground truth
    \item ``partial'' if it captures some but not all key information
    \item ``incorrect'' if it is wrong or irrelevant
\end{itemize}

Question: \{question\}\\
Ground Truth: \{ground\_truth\}\\
Model Response: \{response\}\\
\\
Output only one word: correct, partial, or incorrect.
\end{tcolorbox}

\paragraph{Multi-Turn Metrics.}
Each turn is independently scored by GPT-5.4-nano as 1.0 (correct), 0.5 (partially correct), or 0.0 (incorrect). We report three metrics:

\begin{itemize}[nosep,leftmargin=*]
  \item \textbf{CA (Conversation Accuracy)}: the mean score over all individual turns.
  \item \textbf{TC (Task Completion Rate)}: the proportion of conversations in which every turn is scored as correct (1.0). This captures whether a model can maintain flawless performance throughout an entire session.
  \item \textbf{CR (Chain Retention Rate)}: computed only for Chained Multi-Turn conversations. For each pair of consecutive turns $(t{-}1, t)$, CR measures how often turn $t$ is correct \emph{given that} turn $t{-}1$ was already correct. A low CR indicates difficulty maintaining correctness after a correct turn.
\end{itemize}

\section{Additional Experimental Results}
\label{app:additional_results}

\subsection{Main Dataset Results}
\label{app:main_results}

Tables~\ref{tab:appendix_domain} and~\ref{tab:appendix_dimension} decompose the Overall accuracy from the main table along the domain and dimension axes. Two trends are consistent across nearly all models: (i)~Industrial manuals are systematically easier than IKEA and LEGO, since their drawings emphasize a single mechanical assembly with less cross-instance disambiguation; and (ii)~Semantic questions are 15--30pp higher than Spatial and Temporal questions, indicating that the latter two dimensions remain the dominant source of headroom for current MLLMs.

\begin{table*}[p]
\centering
\footnotesize
\setlength{\tabcolsep}{6pt}
\renewcommand{\arraystretch}{1.12}
\begin{tabular}{@{}l c c c c@{}}
\toprule
\multirow{2}{*}{\textbf{Model}}
  & \multicolumn{3}{c}{\textbf{Domain}}
  & \multirow{2}{*}{\textbf{Mean}} \\
\cmidrule(lr){2-4}
 & \textbf{IKEA} & \textbf{LEGO} & \textbf{Industrial} & \\
\midrule

\rowcolor{zebragray}
\multicolumn{5}{l}{\textit{Closed-Source Models}} \\
GPT-5~\cite{openai2025gpt5}                      & \best{64.7}  & \best{61.8}  & \best{83.4}  & \best{70.0}  \\
Doubao-Seed-2.0-Lite~\cite{bytedance2026seed2} & \sbest{62.9} & \sbest{61.5} & \sbest{82.5} & \sbest{69.0} \\
Gemini-2.5-Pro-Thinking~\cite{google2025gemini25} & 60.5         & 56.8         & 78.9         & 65.4         \\
Seed-1.8~\cite{seed2026seed1}              & 58.6         & 56.3         & 75.3         & 63.4         \\
GPT-5.4-nano~\cite{openai2025gpt5}               & 57.5         & 54.5         & 75.5         & 62.5         \\
Qwen3-VL-235B~\cite{qwen2025qwen3vl}             & 54.6         & 56.9         & 74.0         & 61.8         \\
Gemini-2.5-Flash~\cite{google2025gemini25}       & 56.0         & 52.3         & 71.8         & 60.1         \\
Kimi-K2.5~\cite{moonshot2025kimik25}             & 54.1         & 51.2         & 71.9         & 59.1         \\
Qwen2.5-VL-72B~\cite{bai2025qwen25vl}            & 52.6         & 51.7         & 70.5         & 58.3         \\
Gemini-2.5-Pro~\cite{google2025gemini25}         & 51.7         & 50.9         & 71.6         & 58.1         \\
Gemini-2.5-Flash-Thinking~\cite{google2025gemini25} & 53.5         & 49.7         & 68.9         & 57.4         \\
Gemini-1.5-Pro~\cite{geminiteam2024gemini15}     & 48.7         & 45.5         & 64.2         & 52.8         \\
Gemini-2.0-Flash~\cite{google2025gemini20flash}  & 44.2         & 42.4         & 59.7         & 48.8         \\
GPT-4o~\cite{openai2024gpt4o}                    & 31.6         & 28.1         & 45.0         & 34.9         \\
GPT-4o-mini~\cite{openai2024gpt4omini}           & 25.8         & 26.5         & 40.6         & 31.0         \\
\midrule
\rowcolor{zebragray}
\multicolumn{5}{l}{\textit{Open-Source Models}} \\
InternVL2.5-8B~\cite{chen2024internvl2_5}        & \sbest{40.3} & \best{42.0}  & \best{63.8}  & \best{48.7}  \\
Qwen2.5-VL-7B~\cite{bai2025qwen25vl}             & \best{41.2}  & \sbest{39.2} & \sbest{61.7} & \sbest{47.4} \\
InternVL2.5-4B~\cite{chen2024internvl2_5}        & 35.2         & 37.0         & 59.8         & 44.0         \\
InternVL3-8B~\cite{zhu2025internvl3}             & 35.9         & 36.3         & 59.8         & 44.0         \\
Qwen2.5-VL-3B~\cite{bai2025qwen25vl}             & 35.3         & 33.4         & 52.8         & 40.5         \\
MiniCPM-V-2.6~\cite{yao2024minicpmv}             & 30.8         & 32.5         & 53.0         & 38.8         \\
Phi-4-Multimodal~\cite{abouelenin2025phi4mm}     & 32.8         & 27.6         & 54.3         & 38.2         \\
InternVL3-2B~\cite{zhu2025internvl3}             & 28.5         & 30.3         & 51.2         & 36.7         \\
Phi-3.5-Vision~\cite{abdin2024phi3}              & 27.8         & 28.4         & 49.6         & 35.3         \\
IDEFICS3-8B-LLaMA3~\cite{laurencon2024idefics3}  & 24.6         & 25.1         & 48.2         & 32.6         \\
IDEFICS2-8B~\cite{laurencon2024idefics2}         & 26.9         & 23.6         & 38.3         & 29.6         \\
mPLUG-Owl3-7B~\cite{ye2024mplugowl3}             & 26.7         & 23.9         & 36.2         & 28.9         \\
SmolVLM2-2.2B~\cite{marafioti2025smolvlm}        & 21.4         & 22.5         & 41.3         & 28.4         \\
LLaVA-NeXT-Interleave-7B~\cite{li2024llavainterleave} & 21.5         & 20.4         & 37.3         & 26.4         \\
LLaVA-OneVision-7B~\cite{li2024llavaonevision}   & 19.8         & 20.8         & 37.6         & 26.0         \\
Mantis-8B~\cite{jiang2024mantis}                 & 21.0         & 20.1         & 30.3         & 23.8         \\
LLaMA-3.2-11B-Vision~\cite{grattafiori2024llama3} & 18.1         & 16.1         & 35.7         & 23.3         \\
LLaVA-1.6-Vicuna-7B~\cite{liu2024llavanext}      & 15.8         & 17.5         & 29.7         & 21.0         \\
\bottomrule
\end{tabular}
\caption{%
  Per-domain breakdown of M$^3$-Bench Overall accuracy (\%).
  Each cell uses the same micro-average aggregation as the main table:
  $(\#\text{MC-Strict correct} + \sum \text{FF score}) / \#\text{cell-done} \times 100$.
  \textbf{Mean} is the unweighted mean over the 3 domains.
  \textbf{Bold} / \underline{underline}: best / second-best within each group.%
}
\label{tab:appendix_domain}
\end{table*}

\begin{table*}[p]
\centering
\footnotesize
\setlength{\tabcolsep}{6pt}
\renewcommand{\arraystretch}{1.12}
\begin{tabular}{@{}l c c c c@{}}
\toprule
\multirow{2}{*}{\textbf{Model}}
  & \multicolumn{3}{c}{\textbf{Dimension}}
  & \multirow{2}{*}{\textbf{Mean}} \\
\cmidrule(lr){2-4}
 & \textbf{Semantic} & \textbf{Spatial} & \textbf{Temporal} & \\
\midrule

\rowcolor{zebragray}
\multicolumn{5}{l}{\textit{Closed-Source Models}} \\
GPT-5~\cite{openai2025gpt5}                      & \sbest{85.8} & \best{64.5}  & \best{66.7}  & \best{72.3}  \\
Doubao-Seed-2.0-Lite~\cite{bytedance2026seed2} & \best{87.9}  & \sbest{63.5} & \sbest{64.6} & \sbest{72.0} \\
Gemini-2.5-Pro-Thinking~\cite{google2025gemini25} & 85.0         & 58.8         & 61.3         & 68.4         \\
Seed-1.8~\cite{seed2026seed1}              & 81.7         & 56.7         & 59.8         & 66.1         \\
GPT-5.4-nano~\cite{openai2025gpt5}               & 82.9         & 58.6         & 56.8         & 66.1         \\
Qwen3-VL-235B~\cite{qwen2025qwen3vl}             & 77.6         & 58.5         & 57.6         & 64.6         \\
Gemini-2.5-Flash~\cite{google2025gemini25}       & 82.5         & 57.0         & 53.2         & 64.3         \\
Kimi-K2.5~\cite{moonshot2025kimik25}             & 81.4         & 54.4         & 53.1         & 63.0         \\
Qwen2.5-VL-72B~\cite{bai2025qwen25vl}            & 74.3         & 54.6         & 54.1         & 61.0         \\
Gemini-2.5-Pro~\cite{google2025gemini25}         & 81.3         & 54.5         & 51.2         & 62.4         \\
Gemini-2.5-Flash-Thinking~\cite{google2025gemini25} & 81.7         & 54.3         & 49.9         & 61.9         \\
Gemini-1.5-Pro~\cite{geminiteam2024gemini15}     & 70.0         & 47.6         & 48.9         & 55.5         \\
Gemini-2.0-Flash~\cite{google2025gemini20flash}  & 63.5         & 47.3         & 44.1         & 51.6         \\
GPT-4o~\cite{openai2024gpt4o}                    & 39.4         & 35.9         & 32.7         & 36.0         \\
GPT-4o-mini~\cite{openai2024gpt4omini}           & 42.2         & 31.2         & 26.8         & 33.4         \\
\midrule
\rowcolor{zebragray}
\multicolumn{5}{l}{\textit{Open-Source Models}} \\
InternVL2.5-8B~\cite{chen2024internvl2_5}        & 58.7         & \best{46.0}  & \best{46.3}  & \sbest{50.4} \\
Qwen2.5-VL-7B~\cite{bai2025qwen25vl}             & \best{69.2}  & 44.8         & \sbest{40.6} & \best{51.5}  \\
InternVL2.5-4B~\cite{chen2024internvl2_5}        & 58.1         & 41.6         & 39.9         & 46.6         \\
InternVL3-8B~\cite{zhu2025internvl3}             & 55.8         & \sbest{44.9} & 39.2         & 46.6         \\
Qwen2.5-VL-3B~\cite{bai2025qwen25vl}             & \sbest{61.5} & 39.2         & 33.4         & 44.7         \\
MiniCPM-V-2.6~\cite{yao2024minicpmv}             & 57.0         & 35.7         & 33.6         & 42.1         \\
Phi-4-Multimodal~\cite{abouelenin2025phi4mm}     & 57.0         & 36.7         & 32.1         & 41.9         \\
InternVL3-2B~\cite{zhu2025internvl3}             & 51.6         & 36.3         & 31.3         & 39.8         \\
Phi-3.5-Vision~\cite{abdin2024phi3}              & 47.3         & 33.4         & 31.7         & 37.5         \\
IDEFICS3-8B-LLaMA3~\cite{laurencon2024idefics3}  & 47.7         & 30.1         & 28.2         & 35.4         \\
IDEFICS2-8B~\cite{laurencon2024idefics2}         & 43.4         & 26.5         & 26.0         & 32.0         \\
mPLUG-Owl3-7B~\cite{ye2024mplugowl3}             & 39.6         & 29.3         & 24.9         & 31.2         \\
SmolVLM2-2.2B~\cite{marafioti2025smolvlm}        & 41.8         & 23.4         & 25.8         & 30.3         \\
LLaVA-NeXT-Interleave-7B~\cite{li2024llavainterleave} & 38.9         & 24.1         & 22.9         & 28.6         \\
LLaVA-OneVision-7B~\cite{li2024llavaonevision}   & 41.1         & 24.1         & 21.4         & 28.9         \\
Mantis-8B~\cite{jiang2024mantis}                 & 33.8         & 20.4         & 21.7         & 25.3         \\
LLaMA-3.2-11B-Vision~\cite{grattafiori2024llama3} & 46.6         & 13.2         & 19.5         & 26.4         \\
LLaVA-1.6-Vicuna-7B~\cite{liu2024llavanext}      & 33.1         & 16.4         & 18.7         & 22.8         \\
\bottomrule
\end{tabular}
\caption{%
  Per-dimension breakdown of M$^3$-Bench Overall accuracy (\%).
  Each cell uses the same micro-average aggregation as the main table:
  $(\#\text{MC-Strict correct} + \sum \text{FF score}) / \#\text{cell-done} \times 100$.
  \textbf{Mean} is the unweighted mean over the 3 dimensions.
  \textbf{Bold} / \underline{underline}: best / second-best within each group.%
}
\label{tab:appendix_dimension}
\end{table*}

\subsection{Unanswerable Question Results}
\label{app:ua_results}
\begin{table*}[p]
\centering\footnotesize\setlength{\tabcolsep}{2.5pt}\renewcommand{\arraystretch}{1.05}
\begin{tabular}{@{}l rr rrrrrrrrrr r@{}}
\toprule
\multirow{2}{*}{\textbf{Model}} & \multicolumn{2}{c}{\textbf{Overall MC}} & \multicolumn{10}{c}{\textbf{Per-Strategy MC Accuracy}} & \multirow{2}{*}{\textbf{FF (\%)}} \\
\cmidrule(lr){2-3}\cmidrule(lr){4-13}
\textbf{} & \textbf{Acc.} & \textbf{Strict} & \multicolumn{2}{c}{\textbf{Img.Swap}} & \multicolumn{2}{c}{\textbf{Ent.Mod.}} & \multicolumn{2}{c}{\textbf{All-Wrong}} & \multicolumn{2}{c}{\textbf{Img.Shuf.}} & \multicolumn{2}{c}{\textbf{Cross-Inj.}} & \\
 & & & A & S & A & S & A & S & A & S & A & S & \\
\midrule
\rowcolor{zebragray}\multicolumn{14}{l}{\textit{Closed-Source Models}} \\
GPT-5~\cite{openai2025gpt5} & 35.9 & 19.5 & 60.9 & 34.8 & 10.5 & 3.9 & 50.7 & 30.2 & 18.3 & 2.2 & 45.2 & 30.0 & 0.00 \\
Doubao-Seed-2.0-Lite~\cite{bytedance2026seed2} & 31.7 & 24.5 & 54.3 & 44.2 & 9.9 & 5.8 & 40.8 & 27.5 & 2.9 & 1.2 & 51.0 & 43.3 & 0.00 \\
Gemini-2.5-Pro-Thinking~\cite{google2025gemini25} & 31.7 & 16.9 & 57.7 & 34.8 & 9.6 & 4.0 & 24.2 & 3.0 & 0.2 & 0.0 & 59.8 & 32.9 & 0.09 \\
Seed-1.8~\cite{seed2026seed1} & 56.9 & 48.3 & 79.6 & 73.5 & 34.0 & 25.4 & 46.2 & 32.5 & 50.4 & 35.9 & 77.1 & 70.4 & 0.00 \\
GPT-5.4-nano~\cite{openai2025gpt5} & 24.4 & 15.3 & 48.8 & 32.3 & 8.0 & 3.4 & 10.2 & 5.8 & 2.0 & 0.0 & 37.7 & 25.0 & 0.00 \\
Qwen3-VL-235B~\cite{qwen2025qwen3vl} & 44.3 & 26.5 & 69.7 & 48.1 & 22.2 & 13.6 & 19.5 & 7.0 & 47.7 & 5.4 & 58.3 & 40.4 & 0.17 \\
Gemini-2.5-Flash~\cite{google2025gemini25} & 31.6 & 16.6 & 53.1 & 32.0 & 13.9 & 5.7 & 15.8 & 2.0 & 6.4 & 0.0 & 60.0 & 33.5 & 0.09 \\
Kimi-K2.5~\cite{moonshot2025kimik25} & 52.6 & 38.0 & 79.0 & 65.4 & 32.2 & 19.1 & 45.0 & 25.8 & 16.6 & 2.7 & 78.3 & 60.4 & 0.00 \\
Qwen2.5-VL-72B~\cite{bai2025qwen25vl} & 55.5 & 39.3 & 81.1 & 67.9 & 34.7 & 22.0 & 29.0 & 15.2 & 60.4 & 15.4 & 65.0 & 53.3 & 0.17 \\
Gemini-2.5-Pro~\cite{google2025gemini25} & 31.2 & 15.1 & 57.3 & 32.5 & 9.8 & 3.6 & 18.8 & 3.0 & 0.5 & 0.0 & 59.8 & 25.0 & 0.00 \\
Gemini-2.5-Flash-Thinking~\cite{google2025gemini25} & 30.3 & 14.0 & 51.3 & 27.9 & 13.7 & 4.6 & 13.2 & 2.2 & 7.3 & 0.0 & 55.6 & 25.6 & 0.17 \\
Gemini-1.5-Pro~\cite{geminiteam2024gemini15} & 22.4 & 13.2 & 43.3 & 25.6 & 6.4 & 3.2 & 12.5 & 5.5 & 0.7 & 0.0 & 40.2 & 26.5 & 0.17 \\
Gemini-2.0-Flash~\cite{google2025gemini20flash} & 21.7 & 11.2 & 44.8 & 27.1 & 11.9 & 4.5 & 8.8 & 2.0 & 2.4 & 0.0 & 16.2 & 5.2 & 0.17 \\
GPT-4o~\cite{openai2024gpt4o} & 57.6 & 28.0 & 79.0 & 50.1 & 30.5 & 11.2 & 37.8 & 6.8 & 88.0 & 17.6 & 69.2 & 44.4 & 0.00 \\
GPT-4o-mini~\cite{openai2024gpt4omini} & 33.5 & 18.8 & 51.1 & 35.8 & 26.0 & 12.5 & 10.2 & 3.5 & 20.0 & 0.7 & 39.0 & 20.4 & 0.00 \\
\midrule
\rowcolor{zebragray}\multicolumn{14}{l}{\textit{Open-Source Models}} \\
InternVL2.5-8B~\cite{chen2024internvl2_5} & 40.3 & 15.3 & 52.4 & 24.7 & 32.0 & 9.8 & 12.8 & 3.5 & 66.5 & 20.5 & 32.9 & 11.7 & 0.00 \\
Qwen2.5-VL-7B~\cite{bai2025qwen25vl} & 40.8 & 25.8 & 65.7 & 49.0 & 31.7 & 18.1 & 18.2 & 9.8 & 20.3 & 1.5 & 37.5 & 20.6 & 0.00 \\
InternVL2.5-4B~\cite{chen2024internvl2_5} & 46.7 & 15.1 & 58.4 & 23.9 & 36.4 & 13.6 & 30.2 & 7.0 & 65.8 & 9.8 & 42.5 & 7.3 & 0.00 \\
InternVL3-8B~\cite{zhu2025internvl3} & 13.1 & 6.9 & 25.2 & 15.0 & 12.4 & 5.3 & 3.5 & 1.2 & 0.0 & 0.0 & 2.3 & 0.4 & 0.09 \\
Qwen2.5-VL-3B~\cite{bai2025qwen25vl} & 33.9 & 14.7 & 49.5 & 28.6 & 20.4 & 9.6 & 13.8 & 7.5 & 58.4 & 2.4 & 27.1 & 9.0 & 0.00 \\
MiniCPM-V-2.6~\cite{yao2024minicpmv} & 23.6 & 14.4 & 35.4 & 24.6 & 22.7 & 11.2 & 4.5 & 1.2 & 16.4 & 7.6 & 17.5 & 13.1 & 0.00 \\
Phi-4-MM~\cite{abouelenin2025phi4mm} & 14.6 & 12.3 & 14.1 & 11.8 & 6.4 & 4.3 & 3.5 & 1.0 & 52.6 & 51.8 & 16.2 & 11.7 & 0.00 \\
InternVL3-2B~\cite{zhu2025internvl3} & 5.0 & 0.9 & 7.3 & 1.4 & 5.7 & 1.2 & 0.8 & 0.2 & 0.7 & 0.0 & 4.4 & 0.2 & 0.00 \\
Phi-3.5-Vision~\cite{abdin2024phi3} & 10.3 & 6.9 & 10.0 & 7.2 & 8.8 & 7.2 & 3.0 & 2.0 & 32.3 & 15.4 & 2.5 & 2.1 & 0.00 \\
IDEFICS3-8B~\cite{laurencon2024idefics3} & 6.0 & 1.3 & 8.8 & 2.3 & 3.9 & 1.3 & 1.5 & 0.8 & 13.0 & 0.2 & 2.3 & 0.0 & 0.00 \\
IDEFICS2-8B~\cite{laurencon2024idefics2} & 9.6 & 1.8 & 16.4 & 3.7 & 6.4 & 1.1 & 5.8 & 1.5 & 12.5 & 0.7 & 1.5 & 0.0 & 0.00 \\
mPLUG-Owl3-7B~\cite{ye2024mplugowl3} & 21.2 & 11.1 & 27.5 & 17.0 & 27.9 & 14.4 & 1.0 & 0.8 & 17.8 & 1.5 & 5.0 & 2.9 & 0.00 \\
SmolVLM2-2.2B~\cite{marafioti2025smolvlm} & 25.9 & 16.3 & 30.5 & 18.9 & 20.7 & 10.1 & 11.0 & 4.2 & 56.5 & 46.7 & 15.2 & 11.0 & 0.00 \\
LLaVA-Interleave-7B~\cite{li2024llavainterleave} & 0.6 & 0.3 & 0.2 & 0.0 & 0.1 & 0.1 & 0.0 & 0.0 & 4.9 & 2.7 & 0.0 & 0.0 & 0.00 \\
LLaVA-OneVision-7B~\cite{li2024llavaonevision} & 0.4 & 0.4 & 1.1 & 1.1 & 0.1 & 0.1 & 0.0 & 0.0 & 0.0 & 0.0 & 0.0 & 0.0 & 0.00 \\
Mantis-8B~\cite{jiang2024mantis} & 1.7 & 1.3 & 3.4 & 2.8 & 1.2 & 0.7 & 0.2 & 0.2 & 0.0 & 0.0 & 1.0 & 0.8 & 0.00 \\
LLaMA-3.2-11B~\cite{grattafiori2024llama3} & 3.7 & 1.2 & 5.1 & 3.0 & 2.7 & 0.8 & 0.2 & 0.0 & 10.0 & 0.0 & 0.6 & 0.0 & 0.00 \\
LLaVA-1.6-7B~\cite{liu2024llavanext} & 3.8 & 0.0 & 1.4 & 0.0 & 0.1 & 0.1 & 0.0 & 0.0 & 32.0 & 0.0 & 0.0 & 0.0 & 0.00 \\
\bottomrule
\end{tabular}
\caption{UA benchmark results: overall and per-strategy MC accuracy (\%) and open-ended refusal rate (\%). \textbf{Acc.}: standard MC accuracy (round~0 only); \textbf{Strict}: CircularEval-Strict~\cite{liu2024mmbench} (all 5 circular-shift rounds predict ``E''). \textbf{Img.Swap}: image swap; \textbf{Ent.Mod.}: entity modification; \textbf{All-Wrong}: all-wrong options; \textbf{Img.Shuf.}: image shuffle; \textbf{Cross-Inj.}: cross-field injection. \textbf{FF (\%)}: free-form (open-ended) refusal rate, which is near zero for all models, indicating a systematic failure to abstain from unanswerable open-ended questions.}
\label{tab:ua_strategy}
\end{table*}

Table~\ref{tab:ua_strategy} reports full UA results for all 33 models across the five construction strategies. The large Acc.--Strict gap on every model indicates positional sensitivity rather than genuine recognition of unanswerability. Image Shuffle and Cross-field Injection are the easiest strategies, while Entity Modification and All-Wrong Options are the hardest, suggesting models detect visual inconsistencies more readily than semantic implausibility.

\subsection{Multi-Turn Results}
\label{app:mt_results}

\begin{table*}[p]
\centering
\footnotesize
\setlength{\tabcolsep}{4.5pt}
\renewcommand{\arraystretch}{1.12}
\begin{tabular}{@{}l ccc cc@{}}
\toprule
\multirow{2}{*}{\textbf{Model}}
  & \multicolumn{3}{c}{\textbf{CA (\%)}}
  & \multirow{2}{*}{\textbf{TC (\%)}}
  & \multirow{2}{*}{\textbf{CR (\%)}} \\
\cmidrule(lr){2-4}
 & \textbf{All} & \textbf{Indep.} & \textbf{Chain} & & \\
\midrule
\rowcolor{zebragray}
\multicolumn{6}{l}{\textit{Closed-Source Models}} \\
GPT-5~\cite{openai2025gpt5}                              & \best{71.6} & \sbest{66.9}& \best{81.9} & \best{11.1} & \sbest{39.4}\\
GPT-5.4-nano~\cite{openai2025gpt5}                       & 69.7        & 64.6        & \sbest{81.1}& 6.9         & 38.0        \\
GPT-4o~\cite{openai2024gpt4o}                            & 65.0        & 59.0        & 78.2        & 4.9         & 29.3        \\
GPT-4o-mini~\cite{openai2024gpt4omini}                   & 57.6        & 51.2        & 71.7        & 2.1         & 22.3        \\
\addlinespace[1pt]
Doubao-Seed-2.0-Lite~\cite{bytedance2026seed2}     & \sbest{71.4}& \best{67.6} & 79.8        & \best{11.1} & \best{40.2} \\
Seed-1.8~\cite{seed2026seed1}                      & 70.4        & 65.8        & 80.8        & \sbest{10.1}& 38.9        \\
\addlinespace[1pt]
Kimi-K2.5~\cite{moonshot2025kimik25}                     & 67.8        & 63.5        & 77.3        & 5.5         & 32.1        \\
\addlinespace[1pt]
Gemini-2.5-Pro-Thinking~\cite{google2025gemini25}        & 67.7        & 65.2        & 73.3        & 5.4         & 31.4        \\
Gemini-2.5-Flash~\cite{google2025gemini25}               & 59.9        & 57.5        & 65.3        & 3.1         & 27.2        \\
Gemini-2.5-Flash-Thinking~\cite{google2025gemini25}      & 58.9        & 55.9        & 65.5        & 3.1         & 27.6        \\
Gemini-2.5-Pro~\cite{google2025gemini25}                 & 55.0        & 56.7        & 51.3        & 0.6         & 17.8        \\
Gemini-1.5-Pro~\cite{geminiteam2024gemini15}             & 54.4        & 49.3        & 65.8        & 2.1         & 21.5        \\
Gemini-2.0-Flash~\cite{google2025gemini20flash}          & 53.9        & 49.0        & 64.5        & 1.0         & 19.7        \\
\addlinespace[1pt]
Qwen3-VL-235B~\cite{qwen2025qwen3vl}                    & 61.7        & 56.8        & 72.8        & 3.9         & 25.2        \\
Qwen2.5-VL-72B~\cite{bai2025qwen25vl}                   & 53.9        & 49.3        & 64.1        & 1.3         & 21.0        \\
\midrule
\rowcolor{zebragray}
\multicolumn{6}{l}{\textit{Open-Source Models}} \\
InternVL3-8B~\cite{zhu2025internvl3}                    & \best{48.2} & \sbest{42.7}& \sbest{60.6}& \sbest{1.1} & \best{16.1} \\
InternVL2.5-8B~\cite{chen2024internvl2_5}               & 47.4        & \sbest{42.7}& 57.9        & 0.7         & 14.4        \\
InternVL2.5-4B~\cite{chen2024internvl2_5}               & 44.0        & 39.0        & 55.1        & \sbest{1.1} & 14.3        \\
InternVL3-2B~\cite{zhu2025internvl3}                    & 40.1        & 35.0        & 51.5        & 0.4         & 10.3        \\
\addlinespace[1pt]
Qwen2.5-VL-7B~\cite{bai2025qwen25vl}                    & \sbest{48.0}& \best{43.0} & 59.0        & 0.7         & 14.4        \\
Qwen2.5-VL-3B~\cite{bai2025qwen25vl}                    & 39.3        & 33.0        & 53.4        & 0.3         & 11.8        \\
\addlinespace[1pt]
MiniCPM-V-2.6~\cite{yao2024minicpmv}                    & 47.8        & 41.6        & \best{61.6} & \best{1.5}  & \sbest{15.8}\\
\addlinespace[1pt]
Phi-3.5-Vision~\cite{abdin2024phi3}                     & 42.4        & 36.2        & 56.2        & 0.6         & 12.1        \\
Phi-4-Multimodal~\cite{abouelenin2025phi4mm}             & 36.2        & 33.0        & 43.2        & 0.1         & 8.1         \\
\addlinespace[1pt]
LLaVA-OneVision-7B~\cite{li2024llavaonevision}          & 40.4        & 35.3        & 51.7        & 0.1         & 8.4         \\
LLaVA-NeXT-Interleave-7B~\cite{li2024llavainterleave}   & 38.4        & 33.5        & 49.2        & 0.1         & 8.0         \\
LLaVA-1.6-Vicuna-7B~\cite{liu2024llavanext}             & 28.8        & 24.0        & 39.3        & 0.0         & 2.5         \\
\addlinespace[1pt]
IDEFICS3-8B-LLaMA3~\cite{laurencon2024idefics3}         & 39.1        & 33.9        & 50.6        & 0.1         & 9.7         \\
IDEFICS2-8B~\cite{laurencon2024idefics2}                & 24.2        & 20.0        & 33.4        & 0.0         & 3.0         \\
\addlinespace[1pt]
LLaMA-3.2-11B-Vision~\cite{grattafiori2024llama3}       & 38.7        & 33.7        & 49.7        & 0.0         & 8.4         \\
\addlinespace[1pt]
mPLUG-Owl3-7B~\cite{ye2024mplugowl3}                   & 37.4        & 31.1        & 51.3        & 0.0         & 5.4         \\
\addlinespace[1pt]
SmolVLM2-2.2B~\cite{marafioti2025smolvlm}               & 35.1        & 31.0        & 44.1        & 0.0         & 6.3         \\
\addlinespace[1pt]
Mantis-8B~\cite{jiang2024mantis}                        & 30.2        & 25.0        & 41.6        & 0.0         & 3.9         \\
\bottomrule
\end{tabular}
\caption{%
  Full multi-turn evaluation results on \textbf{M$^3$-Bench} (all values in \%).
  \textbf{CA}: mean turn-level score;
  \textbf{Indep.}/\textbf{Chain}: Independent and Chained conversation subsets;
  \textbf{TC}: task completion rate (all turns correct);
  \textbf{CR}: chain retention rate (Chained only).
  \textbf{Bold} / \underline{underline}: best / second-best per group.%
}
\label{tab:mt_full}
\end{table*}

Table~\ref{tab:mt_full} reports the complete multi-turn results for all 33 models: Chained conversations consistently outperform Independent ones in CA thanks to prior-turn cues, while TC stays near zero even for top models—sustaining correctness across an entire session is markedly harder than per-turn accuracy.

\subsection{Data Contamination: MIA Setup and Full Results}
\label{app:mia}

\paragraph{Setup.}
We apply eight image corruptions at five severity levels to construct member/non-member pairs.
Grey-box: MaxRényi-K\% entropy~\cite{li2024membership} over token logits ($\alpha \in \{0.5,1.0,2.0,\infty\}$, K\% $\in \{0,10,50,100\}$).
Black-box: KCMP accuracy and description consistency.
Open-source models evaluated: Qwen2.5-VL-7B, InternVL2.5-8B, LLaVA-OneVision-7B, Phi-3.5-Vision. Proprietary APIs: GPT-4o, Gemini-2.5-Pro, Doubao-Seed-2.0-Lite.

\begin{figure}[h]
    \centering
    \includegraphics[width=\linewidth]{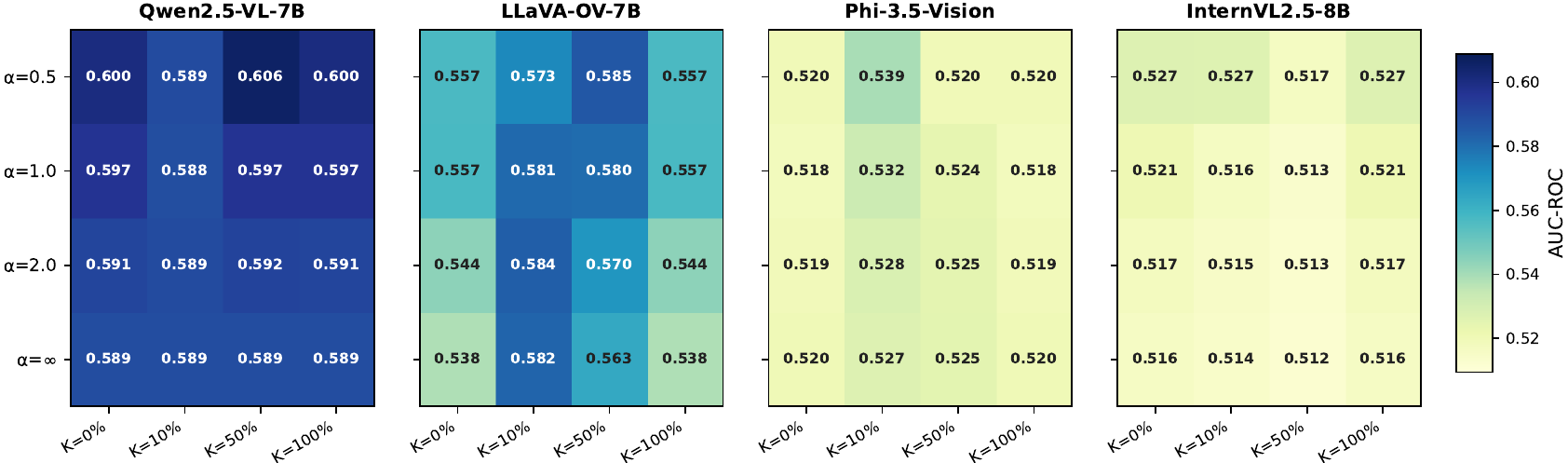}
    \caption{AUC-ROC heatmap for all grey-box models across hyperparameter combinations. All values remain near 0.5, confirming the null result is robust to hyperparameter choice.}
    \label{fig:mia_heatmap}
\end{figure}

\begin{figure}[h]
    \centering
    \includegraphics[width=\linewidth]{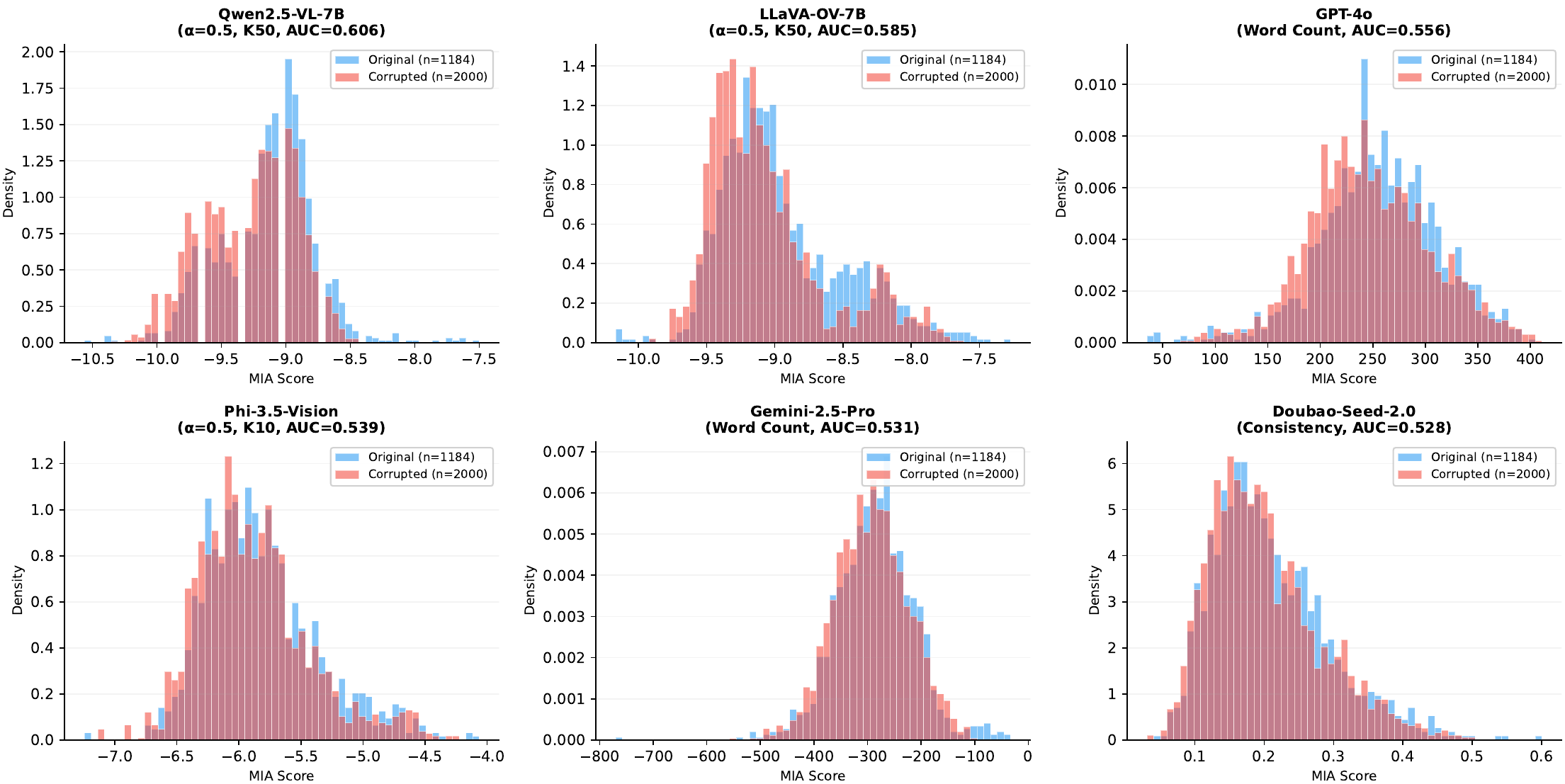}
    \caption{Score distributions for original (member) vs.\ corrupted (non-member) images across grey-box and black-box models. The near-complete overlap between the two distributions further confirms the absence of a meaningful membership signal.}
    \label{fig:mia_dist}
\end{figure}

\paragraph{Full Results.}
Figure~\ref{fig:mia_heatmap} shows AUC values across all grey-box hyperparameter combinations, confirming that the null result is robust to the choice of $\alpha$ and K\%.
Figure~\ref{fig:mia_dist} shows the score distributions for original vs.\ corrupted images, where near-complete overlap across all models further confirms the absence of a meaningful membership signal.

\end{document}